\pdfoutput=1
\documentclass[letterpaper]{article} 
\usepackage[preprint]{aaai2027}  
\usepackage[hyphens]{url}  
\usepackage{graphicx} 
\usepackage{natbib}  
\usepackage{caption} 
\usepackage{booktabs}       
\usepackage{amsfonts}       
\usepackage{amsmath}        
\usepackage{subcaption}     
\usepackage{multirow}       
\usepackage{algorithm,algpseudocode} 

\newcommand{\bQ}{\mathbf{Q}}
\newcommand{\bK}{\mathbf{K}}
\newcommand{\fenc}{f_{\mathrm{enc}}}
\newcommand{\SlotAttention}{\mathrm{SlotAttention}}

\title{SOLID: Slot-Oriented Learning with Instance\\
Denoising for Vehicle Routing Problems}
\author{
    Loc Nguyen\textsuperscript{\rm 1}\equalcontrib,
    Nguyen Khanh Long\textsuperscript{\rm 1}\equalcontrib,
    Nguyen Tran Minh Nhat\textsuperscript{\rm 1},
    Pham Vu Tuan Dat\textsuperscript{\rm 1},\\
    Long Doan\textsuperscript{\rm 2},
    Vu Gia Nam\textsuperscript{\rm 1},
    Huynh Thi Thanh Binh\textsuperscript{\rm 1}
}
\affiliations{
    \textsuperscript{\rm 1}Hanoi University of Science and Technology, Hanoi, Vietnam\\
    \textsuperscript{\rm 2}George Mason University, Fairfax, VA, USA\\
    loc.nm235765@sis.hust.edu.vn, long.nk236042@sis.hust.edu.vn, nhat.ntm235986@sis.hust.edu.vn,\\
    dat.pvt251081m@sis.hust.edu.vn, ldoan5@gmu.edu, nam.vg235982@sis.hust.edu.vn, binhht@soict.hust.edu.vn
}

\begin{document}

\maketitle

\begin{abstract}
    Vehicle Routing Problems (VRPs) arise across many real-world constraint combinations. Recent neural combinatorial optimization approaches perform well on individual variants but often fail to generalize across unseen constraint combinations. We hypothesize that existing neural decoders entangle local feasibility signals (current vehicle state) with global structural signals (spatial organization of the instance), tying learned decisions to the training constraint set. We introduce SOLID (Slot-Oriented Learning with Instance Denoising), which separates these signals through a dual-pointer decoder with capped score-level gating. Node embeddings are compressed into routing-region representations via Slot Attention for global structure, paired with a node pointer for local feasibility. An auxiliary denoising objective regularizes the slots during training and is discarded at inference with no added cost. Across 16 VRP variants, including combinations unseen during training, SOLID consistently outperforms strong baselines, especially out-of-distribution. These results suggest that explicitly separating signals improves the generalization of neural routing models.
\end{abstract}

\begin{links}
    \link{Code}{https://github.com/minhloc29/SOLID}
\end{links}

\section{Introduction}
\label{sec:intro}

\begin{figure}[t]
    \centering
    \includegraphics[width=\columnwidth]{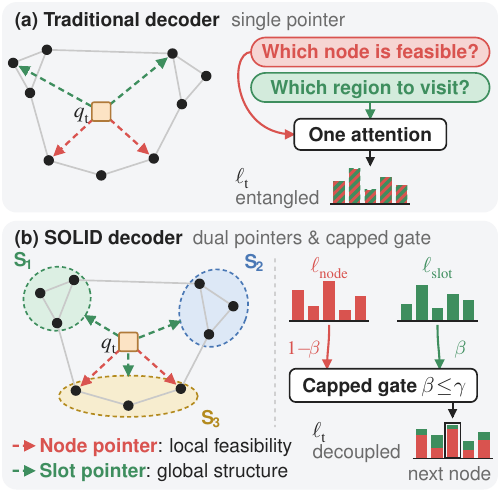}
    \caption{
    Traditional decoders may entangle local feasibility and global structural signals within a single attention operation. SOLID separates these signals using dual pointers and combines their outputs through score-level gating.
    }
    \label{fig:overview}
\end{figure}

Vehicle Routing Problems (VRPs) are fundamental combinatorial optimization
problems with broad applications in logistics, transportation, and supply
chain management. Due to their NP-hard nature~\citep{lenstra1981complexity}, exact solvers become intractable at scale, motivating a long line of research on heuristic
methods such as Lin-Kernighan-Helsgaun (LKH)~\citep{helsgaun2017extension},
Hybrid Genetic Search (HGS)~\citep{vidal2022hybrid}, and
OR-Tools~\citep{furnon2023ortools}, among others~\citep{tam2025evolving,ly2026genetic,hung2025adaptive}.

While these approaches achieve strong empirical performance, they rely on
handcrafted rules and problem-specific engineering, limiting adaptability to
new constraint combinations. Recent neural combinatorial optimization methods~\citep{kool2018attention,kwon2020pomo,bello2016neural} offer an alternative by learning routing policies end-to-end from problem instances. Built on attention-based
encoder--decoder architectures and trained with reinforcement learning~\citep{kool2018attention,kwon2020pomo,vinyals2015pointer},
these models achieve competitive performance with fast inference. However,
many such models specialize to a single VRP variant and exhibit poor
generalization when deployed on unseen constraint combinations, suggesting
that they miss structural regularities shared across routing problems.

We hypothesize that existing neural VRP decoders conflate local feasibility and
global structure by processing both through a single query over node
embeddings. This coupling may tie learned decision patterns to the training
constraints and weaken transfer when constraint combinations change.

We propose \textbf{SOLID}, a framework grounded in the principle of \emph{explicit
pathway decoupling}. The core architectural contribution is a dual-pointer decoder that maintains two specialized pointers:
a node pointer that scores candidates based on local vehicle state and
node-level context, and a slot pointer that scores candidates based on
global structural context extracted by a learned slot-based
representation. These two score distributions are combined through a capped score-level gate that learns how much global
structure to incorporate alongside local context, with a fixed cap that ensures stable
optimization under the high-variance gradients of REINFORCE.

Slot Attention~\citep{locatello2020object} maps the $N$ node embeddings
to $K$ latent vectors, called slots, that summarize the global structure. We show that
these representations exhibit partial but above-random consistency across
VRP variants while adapting to changes in the active constraints.
To further stabilize slot representations during training, we introduce
a noise-prediction auxiliary loss: conditioned on the slots, a lightweight
denoiser predicts the Gaussian component of mixture-corrupted node features. This
encourages slots to encode robust structural information. We evaluate SOLID across 16 VRP variants, six seen during training and ten
held out entirely. SOLID's advantage is concentrated on unseen variants:
in-distribution gains over strong neural baselines are frequently small,
whereas zero-shot gains are larger and more consistent. This pattern supports
the hypothesis that pathway decoupling aids transfer rather than
merely fitting the training distribution.

Our contributions are as follows: (i) a dual-pointer decoder with capped
score-level gating that decouples local feasibility from global structural
signals; (ii) a slot-based structural encoder, regularized by a denoising
auxiliary objective, that learns structural slot representations shared across
VRP variants; and (iii) validation of the slot representations through random
and geometric baselines and a downstream slot-assignment ablation.
Appendices~A--G follow the~\mbox{references}.

\section{Related Work}

\subsection{Neural VRP Solvers}
Neural approaches to VRP have progressed from supervised imitation learning
to reinforcement learning formulations that optimize routing cost
end-to-end. The Attention Model~\citep{kool2018attention} established the
transformer encoder--decoder paradigm for routing, and
POMO~\citep{kwon2020pomo} improves learning efficiency by exploiting multiple
equivalent solution starts. Later work extends this line along several axes: scalability to larger instances~\citep{jin2023pointerformer,luo2023neural,drakulic2023bq}, improved encoder via graph neural networks and decomposition or learned subproblem selection~\citep{cheng2023select,ye2024glop,zheng2024udc}.
Improvement-based methods combine learned policies with local search or rewriting~\citep{hottung2020neural,ma2021learning,thai2026hybrid}, and inference-time methods such as EAS~\citep{hottung2021efficient} and SGBS~\citep{choo2022simulation} further narrow the gap to exact solvers. We refer readers to recent
surveys~\citep{mazyavkina2021reinforcement,bengio2021machine,vesselinova2020learning}
for broader coverage. Our focus below is on the sub-line of work most
directly relevant to SOLID: generalization across VRP variants.

\subsection{Multi-Task and Generalizable Neural Routing}
A growing line of work addresses generalization across VRP constraint combinations.
POMO-MTL~\citep{liu2024multi} trains a single shared backbone across multiple VRP variants, while MVMoE~\citep{zhou2024mvmoe} adopts a mixture-of-experts design.
\citet{gao2023towards} combine mixed task features with transferable local policies, and \citet{lin2024cross} study transfer across routing problems through pretraining and fine-tuning.
More recently, \emph{generalist} solvers have aimed at foundation-model-style transfer across VRP variants: RouteFinder~\citep{berto2024routefinder} unifies variant-specific attribute handling within a single architecture, CaDA~\citep{li2024cada} conditions routing decisions on the active constraint set through dual attention, SHIELD~\citep{goh2025shield} combines sparsity and hierarchy in a deeper decoder, Scale-Net~\citep{liu2026scale} uses a hierarchical U-Net for cross-scale transfer, and URS~\citep{zhou2025urs} unifies the problem representation for zero-shot generalization.
These methods address generalization through attribute unification, constraint conditioning, expert routing, or adaptive decoder computation.
Recent analyses of decoder design~\citep{huang2025rethinking,cao2026learning} suggest that a single decision pathway handles local and global information poorly. SOLID instead decouples local feasibility and global structure within the decoding decision, and is compatible in principle with the strategies above.

\subsection{Structured Representations for Combinatorial Optimization}
Learning structured representations for combinatorial optimization has
received comparatively limited attention. Graph neural network
encoders~\citep{joshi2019efficient} capture pairwise node
relationships but do not produce higher-level structural summaries of an
instance. Symmetry-based methods such as Sym-NCO~\citep{kim2022sym}
regularize policies using equivalent problem and solution transformations,
but do not construct an explicit structural representation. Slot
Attention~\citep{locatello2020object}, originally proposed for object-centric
representation learning in vision, has since been shown to discover
coherent structural groups in images~\citep{greff2019multi},
videos~\citep{kipf2021conditional}, and object-centric generative models
~\citep{wu2023slotdiffusion} via competitive attention over a small set of
latent vectors. This
principle of structured grouping connects to the information
bottleneck~\citep{tishby2000information} and
$\beta$-VAE~\citep{higgins2017beta}, which motivate learning compact or
disentangled representations by constraining information or latent capacity.
Despite this connection, slot-based representations have not, to
our knowledge, been widely applied to vehicle routing. SOLID is among the
first works to explore them in this setting. Unlike prior slot-based work, which typically evaluates
representation quality via reconstruction or segmentation, we 
validate that the resulting latent vectors carry information useful for a
downstream decision-making task, testing this directly through both
consistency analysis and a downstream routing ablation (\S\ref{sec:ablation}).

\subsection{Auxiliary Objectives for Representation Regularization}
Auxiliary reconstruction objectives have a long history in representation
learning, from denoising autoencoders~\citep{vincent2008extracting} to
masked autoencoders~\citep{he2022masked}. Other training regularizers used in
neural combinatorial optimization include curriculum schedules
~\citep{lisicki2020evaluating} and mixture-of-experts load balancing
~\citep{zhou2024mvmoe}. SOLID instead uses denoising
to regularize a structured intermediate representation through conditional
noise prediction.

\section{Preliminaries}
\label{sec:prelim}

\subsection{Vehicle Routing Problems}
A Vehicle Routing Problem (VRP) is defined on a complete graph
$G = (V, E)$, where $V = \{v_0, v_1, \dots, v_n\}$ consists of a
depot $v_0$ and $n$ customer nodes, for a total of $N=n+1$ nodes. Each
customer is associated with features such
as spatial coordinates, demand, service time, or time windows. A
solution is a set of vehicle routes that originate from the depot and
visit each customer exactly once while satisfying problem-specific constraints.
We represent a solution as a decoding sequence
$\tau=(\pi_1,\ldots,\pi_T)$, including depot visits that delimit vehicle
routes. The objective is to minimize routing cost $c(\tau)$, typically the total
Euclidean route length. We consider a
family of VRP variants that differ in their active constraint sets,
including open routes, backhauls, duration limits, and time windows,
following the benchmark setting of \citet{liu2024multi}.

\subsection{Attention-Based Neural VRP Solvers}
\label{sec:neural_solver}
Neural VRP solvers typically parameterize a stochastic routing policy
$p_\theta(\tau \mid G)$ using attention-based encoder--decoder
architectures~\citep{kool2018attention,kwon2020pomo}. Given a batch of
node-feature tensors $\mathbf{X} \in \mathbb{R}^{B \times N \times F}$,
where $B$, $N$, and $F$ denote the batch size, number of nodes, and input
feature dimension, respectively, the encoder produces contextualized node
embeddings $\mathbf{H}_{\mathrm{nodes}} =
\mathrm{Enc}_\theta(\mathbf{X}) \in \mathbb{R}^{B \times N \times D}$
via self-attention, capturing pairwise relationships between nodes. The
decoder constructs a solution autoregressively: at each step $t$, it
selects the next node $\pi_t$ conditioned on the partial tour
$\pi_{<t}$, yielding, for decoding horizon $T$,
\begin{equation}
    p_\theta(\tau \mid G)
    = \prod_{t=1}^{T} p_\theta(\pi_t \mid \pi_{<t}, G).
\end{equation}
Parameters are optimized to minimize expected routing cost
$\mathbb{E}_{\tau \sim p_\theta(\cdot\mid G)}[c(\tau)]$ via the REINFORCE gradient
estimator~\citep{williams1992simple}, typically with a baseline to
reduce variance. At inference, solutions are decoded greedily or with
instance augmentation to exploit problem symmetries~\citep{kwon2020pomo}.

\subsection{Slot Attention as a Structural Summary}
\label{sec:slot_attention}
Slot Attention~\citep{locatello2020object} maps node embeddings
$\mathbf{H}_{\mathrm{nodes}} \in \mathbb{R}^{B \times N \times D}$ to $K < N$ latent
vectors, called \emph{slots}. At refinement iteration $r$, the current slots
$\mathbf{S}^{(r)} \in \mathbb{R}^{B \times K \times D}$ compete to aggregate
the node embeddings through
\begin{equation}
    \mathbf{A}^{(r)} = \mathrm{softmax}_{K}
    \left(
        \frac{\bQ(\mathbf{S}^{(r)})\bK(\mathbf{H}_{\mathrm{nodes}})^\top}{\sqrt{d_a}}
    \right)
    \in \mathbb{R}^{B \times K \times N},
\end{equation}
where $\bQ$ and $\bK$ are learned query and key projections, $d_a$ is the
attention dimension, and $\mathrm{softmax}_{K}$ normalizes over the $K$ slots
for each node. Weighted node values are then used to update the slots through
the standard recurrent Slot Attention update. After the final refinement
iteration, the output $\mathbf{S}$ contains the $K$ slot representations.
Competition across slots encourages each slot to aggregate a distinct subset
of nodes.
This induces a structured summary, mapping the node-level features
to a small set of latent variables that capture shared structural
patterns. In this work, we interpret slots as latent structural factors for routing
that act as a soft global bias on scoring and support
generalization across VRP variants.

\section{SOLID Framework}
\label{sec:method}

\begin{figure*}[t]
    \centering
    \includegraphics[width=0.933\textwidth]{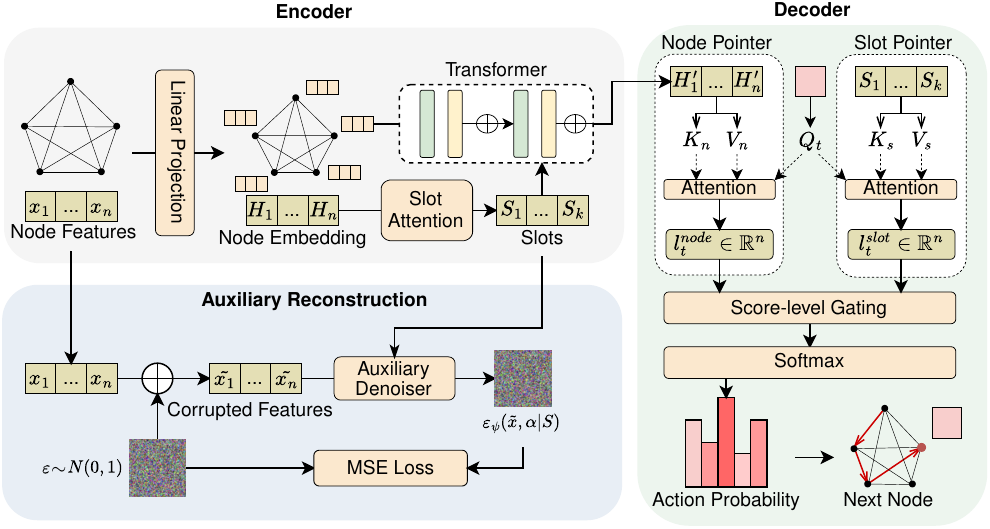}
    \caption{
    Overview of the proposed SOLID architecture. The encoder projects node features into contextual node embeddings, constructs latent slots via Slot Attention, and refines the node embeddings with slot-conditioned transformer layers. During training, an auxiliary denoising branch predicts the Gaussian component of mixture-corrupted node features while conditioning on the learned slot representations. The decoder employs separate node and slot pointers whose outputs are adaptively fused by a score-level gate to produce the next-node distribution.
    }
    \label{fig:arch}
\end{figure*}

\subsection{Slot-Based Structural Encoding}
\label{sec:slot_enc}

Given batched node features $\mathbf{X} \in
\mathbb{R}^{B \times N \times F}$, a backbone encoder produces initial node embeddings
$\mathbf{H}_{\mathrm{nodes}}^{(0)} = \fenc(\mathbf{X}) \in
\mathbb{R}^{B \times N \times D}$. Although these embeddings capture pairwise
relations, they do not explicitly represent higher-level routing structure.
We apply the Slot Attention operator introduced in
\S\ref{sec:slot_attention} to map the $N$ node
embeddings to $K < N$ latent slots:
\begin{equation}
    \mathbf{S} = \SlotAttention(\mathbf{H}_{\mathrm{nodes}}^{(0)})
    \in \mathbb{R}^{B \times K \times D},
\end{equation}
where $\mathbf{S} = [\mathbf{s}_1,\ldots,\mathbf{s}_K]$ is the resulting slot
tensor. The initial slots are parameterized as
\begin{equation}
    \mathbf{s}_{b,k}^{(0)} = \boldsymbol{\mu}_k
    + \boldsymbol{\sigma}_k \odot \boldsymbol{\eta}_{b,k},
    \qquad \boldsymbol{\eta}_{b,k} \sim \mathcal{N}(\mathbf{0},\mathbf{I}),
\end{equation}
where $\boldsymbol{\mu}_k,\boldsymbol{\sigma}_k\in\mathbb{R}^{D}$ are
slot-specific learned parameters shared across instances, and $\odot$ denotes
element-wise multiplication. Noise is sampled during training to discourage
slot collapse. At inference, we set $\boldsymbol{\eta}_{b,k}=\mathbf{0}$ for
deterministic initialization from the distinct means $\boldsymbol{\mu}_k$.

\paragraph{Progressive slot conditioning.}
To integrate global structure, the initial embeddings are refined through
$L$ encoder layers, with slots injected via cross-attention only in later
layers. Let $\mathbf{H}_{\mathrm{nodes}}^{(j)}$ denote the node embeddings
after refinement layer $j$. The slot-conditioned update is
\begin{equation}
\begin{aligned}
    \widehat{\mathbf{H}}_{\mathrm{nodes}}^{(j)}
    &= \mathbf{H}_{\mathrm{nodes}}^{(j)} \\
    &\quad + \mathrm{CrossAttn}\!\left(
        \mathbf{H}_{\mathrm{nodes}}^{(j)},\mathbf{S},\mathbf{S}
    \right), \qquad j \ge \lceil L/2 \rceil.
\end{aligned}
\end{equation}
For $j<\lceil L/2\rceil$, we set
$\widehat{\mathbf{H}}_{\mathrm{nodes}}^{(j)}
=\mathbf{H}_{\mathrm{nodes}}^{(j)}$. Each conditioned representation is then
passed to the next encoder layer as
$\mathbf{H}_{\mathrm{nodes}}^{(j+1)}
=\mathrm{EncoderLayer}_{j+1}
(\widehat{\mathbf{H}}_{\mathrm{nodes}}^{(j)})$ (Appendix~B).
Here, $L$ is the number of encoder layers. Node embeddings serve as queries,
and slots serve as keys and values. This two-phase design first builds local
context, then propagates global structure, ensuring nodes are aware of the
slot context before decoding. We denote the final conditioned embeddings by
$\widetilde{\mathbf{H}}_{\mathrm{nodes}}
=\mathbf{H}_{\mathrm{nodes}}^{(L)}$.

\subsection{Dual-Pointer Decoder}
\label{sec:decoder}

At decoding step $t$, the model selects the next node $\pi_t$ using two
signals: (i) local feasibility and (ii) global structure. Let
$\mathbf{h}_{\mathrm{last},t}\in\mathbb{R}^{B\times P\times D}$ denote the
embedding of the previously selected node, and let
$\mathbf{a}_t\in\mathbb{R}^{B\times P\times F_a}$ denote the dynamic routing attributes, such as
remaining vehicle capacity, current time, and route state. Their concatenation
forms the decoder query
$\mathbf{q}_t=[\mathbf{h}_{\mathrm{last},t}\,\|\,\mathbf{a}_t]
\in\mathbb{R}^{B\times P\times(D+F_a)}$, where $\|$
denotes concatenation. The \emph{node pointer} attends over
$\widetilde{\mathbf{H}}_{\mathrm{nodes}}$ and produces node-wise scores
$\boldsymbol{\ell}_{\mathrm{node},t}\in\mathbb{R}^{B\times P\times N}$,
where $P$ is the number of POMO rollouts per instance. The \emph{slot
pointer} attends over $\mathbf{S}$, combines the resulting context with
$\mathbf{q}_t$ through a residual query, and maps it back to node-wise scores
with a learned slot--node structural bias (Appendix~D),
$\boldsymbol{\ell}_{\mathrm{slot},t}\in\mathbb{R}^{B\times P\times N}$.
The two score tensors are fused into logits by a capped, query-dependent gate:
\begin{align}
   \begin{split}
   \boldsymbol{\ell}_t = &\ \beta(\mathbf{q}_t)c_{\mathrm{clip}}\tanh\!\left(
   \frac{\boldsymbol{\ell}_{\mathrm{slot},t}}{\sqrt{D}}\right) \\
   &+ \left(1-\beta(\mathbf{q}_t)\right)c_{\mathrm{clip}}\tanh\!\left(
   \frac{\boldsymbol{\ell}_{\mathrm{node},t}}{\sqrt{D}}\right),
   \end{split} \label{eq:score} \\[1ex]
   \beta(\mathbf{q}_t) = &\ \gamma\,
   \operatorname{sigmoid}\!\left(g(\mathbf{q}_t)\right), \quad \gamma = 0.3,
   \label{eq:gate}
\end{align}
where $c_{\mathrm{clip}}$ is the logit-clipping constant and $g$ is a learned
pointwise projection from $\mathbb{R}^{D+F_a}$ to $\mathbb{R}$. Thus,
$\beta(\mathbf{q}_t)\in\mathbb{R}^{B\times P\times 1}$ and is broadcast over
the node dimension, and $\gamma$ caps the slot contribution.
Both pointers receive $\mathbf{q}_t$: SOLID separates scoring pathways, not information.

\paragraph{Capped gating.}
This cap prevents premature reliance on less-reliable slot logits early in
training, stabilizing optimization under REINFORCE. After fusion, a feasibility mask
$\mathbf{m}_t\in\mathbb{R}^{B\times P\times N}$ is applied:
\begin{align}
    \boldsymbol{\ell}^{\mathrm{masked}}_t
    &= \boldsymbol{\ell}_t + \mathbf{m}_t, \\
    p_\theta(\cdot\mid\pi_{<t},G)
    &= \mathrm{softmax}\!\left(
       \boldsymbol{\ell}^{\mathrm{masked}}_t\right).
\end{align}
For batch element $b$, trajectory $p$, and candidate node $i$,
$[\mathbf{m}_t]_{b,p,i}=-\infty$ if the node is infeasible (e.g., already
visited or violating an active constraint) and
$[\mathbf{m}_t]_{b,p,i}=0$ otherwise. Thus,
infeasible nodes receive zero probability after softmax.

\subsection{Noise-Prediction Slot Regularization and Training Objective}
\label{sec:denoising}

The slot encoder is trained jointly with the routing policy via
$\mathcal{L}_{\text{policy}}$, which provides task-relevant supervision.
However, RL rewards are sparse and noisy, offering limited fine-grained
guidance about which aspects of the node features the slots $\mathbf{S}$
should preserve. As a result,
slots may overfit to training variants and fail to generalize to unseen
constraint combinations. To address this, we introduce a denoising auxiliary objective
inspired by denoising autoencoders~\citep{vincent2008extracting} and
masked autoencoders~\citep{he2022masked}. Let
$\mathbf{X} \in \mathbb{R}^{B \times N \times F}$ denote the clean node
features. We sample a clean-signal coefficient
$\alpha\sim\mathcal{U}(0,1)$ and construct the mixture-corrupted
input $\widetilde{\mathbf{X}}$ as
\begin{equation}
    \widetilde{\mathbf{X}} = \alpha\mathbf{X}
                 + (1-\alpha)\boldsymbol{\epsilon}, \quad
    \boldsymbol{\epsilon} \sim \mathcal{N}(\mathbf{0},\mathbf{I}).
\end{equation}

A lightweight denoiser $\mathrm{Denoise}_\psi$, consisting of a sinusoidal
coefficient embedding, a cross-attention layer conditioned on $\mathbf{S}$,
and a two-layer transformer, predicts the Gaussian component. The slots
$\mathbf{S}$ are computed from the clean input. Corruption is applied only to
the denoiser input:
\begin{equation}
    \hat{\boldsymbol{\epsilon}} =
    \mathrm{Denoise}_\psi\!\left(
        \widetilde{\mathbf{X}},\, \alpha \;\middle|\; \mathbf{S}
    \right), \qquad
    \mathcal{L}_{\text{aux}} =
    \mathbb{E}_{\alpha,\,\boldsymbol{\epsilon}}\!\left[
        \left\lVert \boldsymbol{\epsilon} -
        \hat{\boldsymbol{\epsilon}} \right\rVert_2^2
    \right].
\end{equation}

Conditioning noise prediction on $\mathbf{S}$ encourages the slots to retain
structure useful for separating clean node features from corruption.
This is a conditional denoising autoencoder, not a diffusion model: there is
no reverse process, iterative denoising, or generative inference.
The SOLID-specific training objective combines POMO policy optimization with
auxiliary regularization:
\begin{equation}
    \mathcal{L} =
    \underbrace{
        \frac{1}{BP}\sum_{i=1}^{B}\sum_{j=1}^{P}
        \left(C_i^j-\overline{C}_i\right)
        \log p_\theta(\tau_i^j\mid G_i)
    }_{\mathcal{L}_{\text{policy}}}
    \;+\; \lambda\,\mathcal{L}_{\text{aux}},
\end{equation}
where $C_i^j=c(\tau_i^j)$ and
$\overline{C}_i=P^{-1}\sum_{j=1}^{P}C_i^j$ is the per-instance POMO
baseline. The sequence log-probability follows the factorization in
Section~\ref{sec:neural_solver}, and $\lambda=0.1$
weights the auxiliary objective in all experiments. The auxiliary loss provides dense,
structured supervision for $\mathbf{S}$ at every training step,
complementing the sparse reward signal from
$\mathcal{L}_{\text{policy}}$. MVMoE-based models additionally retain the
backbone's load-balancing loss (Appendix~B). At inference, the denoiser is
discarded. The remaining slot modules add 1--3\,ms per instance and
7.6--16.6\% parameters (Appendix~D).

\begin{figure*}[t]
    \centering
    \includegraphics[width=\textwidth]{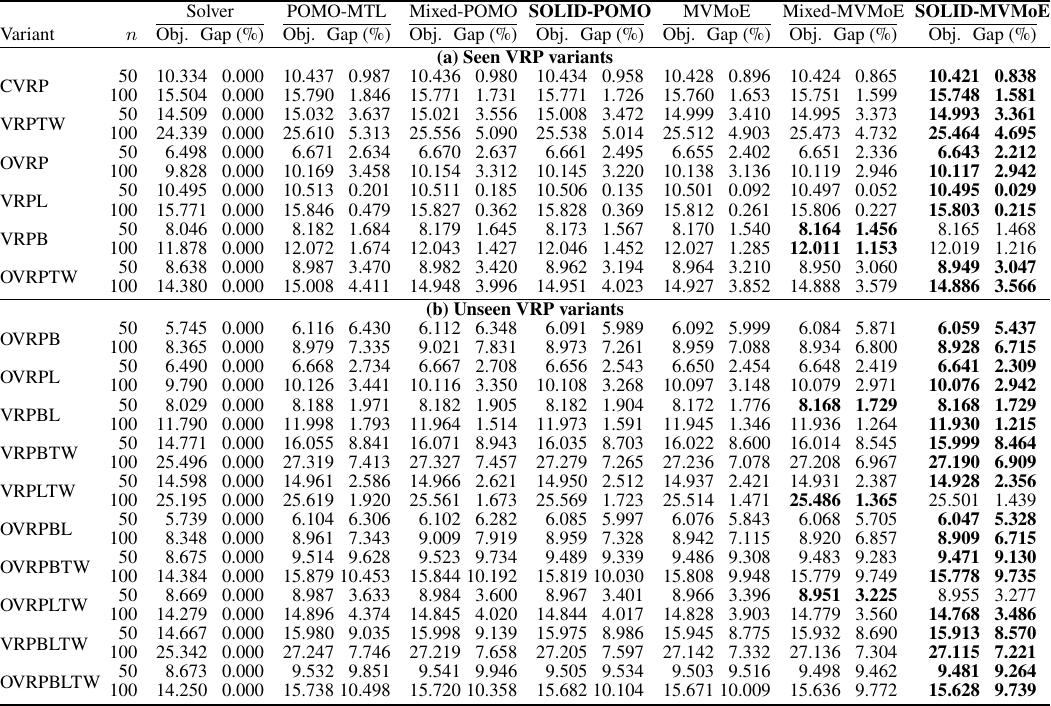}
    \caption{Performance on (a) six seen and (b) ten unseen VRP variants,
    evaluated on 1K test instances. Bold method names denote our models. Bold
    entries denote the best neural result. SOLID-POMO and Mixed-POMO omit the suffix -MTL.}
    \label{fig:benchmark_results}
\end{figure*}

\section{Experiments}
\label{sec:experiments}

\subsection{Experimental Setting}
In this section, we empirically evaluate SOLID on 16 VRP variants
spanning five constraint types. Due to space constraints, we present more
experimental results in Appendix~C. All experiments are
conducted on a machine with an NVIDIA H100 GPU.

\paragraph{Baselines.}\textit{Traditional solvers.} The Solver rows report HGS, LKH-3, or OR-Tools results adopted from
prior work~\citep{zhou2024mvmoe,gao2023towards}, where consistent
experimental settings are used across methods. Full solver configuration
details (iteration limits, time budgets, and hardware) are provided in
Appendix~A.

\textit{Compute-matched neural baselines.} We compare SOLID against four representative multi-task
neural routing baselines spanning two architectural families: dense
sharing methods, including POMO-MTL~\citep{liu2024multi} and its ensemble
variant Mixed-POMO-MTL~\citep{gao2023towards}, and mixture-of-experts
methods, including MVMoE~\citep{zhou2024mvmoe} and
Mixed-MVMoE~\citep{gao2023towards}. All four
baselines and SOLID are retrained under the identical protocol
described below, ensuring a compute-matched comparison.

\textit{Published generalist neural baselines.} We additionally report
published results for CaDA~\citep{li2024cada} and RouteFinder
variants~\citep{berto2024routefinder}. These methods are also neural solvers,
but we treat them separately because they are not retrained under our
compute-matched protocol. Differences in training budgets and evaluation
settings are reported explicitly.

\paragraph{Training.}
We follow the standard training protocol of \citet{kwon2020pomo} and subsequent works.
For all neural solvers, we use the Adam optimizer with a learning rate of $1\times10^{-4}$, weight decay of $1\times10^{-6}$, and a batch size of 128.
Models are trained for 5{,}000 epochs, each consisting of 20{,}000 randomly generated training instances, resulting in a total of 100 million training instances.
The learning rate is decayed by a factor of 10 over the final 10\% of training.

During training, we consider two problem scales, $n \in \{50, 100\}$, following the multi-scale setting of \citet{liu2024multi}.
For multi-task training, the problem set includes CVRP, OVRP, VRPB, VRPL, VRPTW, and OVRPTW.
At each training batch, a problem type is uniformly sampled from the set, and instances are generated on-the-fly according to the corresponding problem definition.
Details of the instance generation procedure are provided in Appendix~A.

For SOLID, we employ a fixed number of slots $K=32$ shared across all tasks (1.6--3.1 nodes per slot).

\paragraph{Inference.}
At inference time, all neural solvers employ greedy decoding with $8\times$ instance augmentation, following \citet{kwon2020pomo}.
For each test instance, the model selects the best solution among the augmented instances.
We report average objective values and optimality gaps over 1{,}000 test
instances for each problem type.

\subsection{Experimental Results}
\paragraph{Performance on seen VRPs.}
Figure~\ref{fig:benchmark_results}(a) summarizes performance on the six seen VRP variants. Across all problem types and scales, each SOLID variant improves over its corresponding backbone. SOLID-MVMoE achieves the lowest neural gap on 10 of 12 settings, while Mixed-MVMoE remains best on VRPB at both scales. SOLID-POMO-MTL also improves over POMO-MTL in all 12 settings. These modest but consistent improvements across backbones support decoupled scoring.

\begin{figure}[t]
    \centering
    \includegraphics[width=\columnwidth]{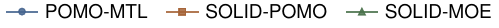}\\
    \subcaptionbox{OVRPB}[0.513\linewidth]{\includegraphics[width=\linewidth]{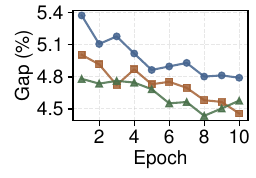}}\hfill
    \subcaptionbox{OVRPBLTW}[0.467\linewidth]{\includegraphics[width=\linewidth]{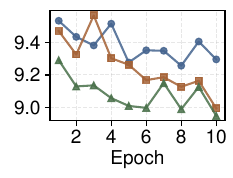}}
    \caption{Fine-tuning performance on representative unseen VRP variants at
    $n=50$. Plot labels SOLID-POMO and SOLID-MOE denote SOLID-POMO-MTL and
    SOLID-MVMoE, respectively.}
    \label{fig:fine_tune_all}
\end{figure}

\paragraph{Generalization on unseen VRPs.}
Figure~\ref{fig:benchmark_results}(b) reports
compositional zero-shot performance on unseen variants. SOLID-MVMoE achieves the
lowest neural gap on 17 of 20 settings and ties for the lowest on one
additional setting. Its relative gains are larger than on the seen variants,
suggesting that SOLID captures structural patterns that transfer beyond the
training distribution. Figure~\ref{fig:fine_tune_all} presents representative
fine-tuning curves at $n=50$, where the SOLID variants generally attain lower
gaps than POMO-MTL.

\paragraph{Published generalist comparison.}
Following the cross-problem evaluation setup of CaDA~\citep{li2024cada}, we compare SOLID-MVMoE
against CaDA and three RouteFinder variants~\citep{berto2024routefinder},
RF-POMO, RF-MoE, and RF-TE. As shown in
Table~\ref{tab:generalist_comparison}, SOLID-MVMoE achieves the lowest average
optimality gap in all four settings, outperforming CaDA and the RouteFinder
variants. For this comparison, SOLID-MVMoE follows CaDA's data and evaluation
protocol, including separate models for $n=50$ and $n=100$ and the
RouteFinder test sets. The published baselines are not rerun, however, so
implementation, hardware, and model capacity are not fully controlled.
Appendix~B provides the complete protocol, while Appendix~C reports
additional benchmark results.

\begin{table}[t]
\centering
\small
\setlength{\tabcolsep}{3pt}
\begin{tabular}{lcccc}
\toprule
\multirow{2}{*}{Method} & \multicolumn{2}{c}{Seen} & \multicolumn{2}{c}{Unseen} \\
\cmidrule(lr){2-3}\cmidrule(lr){4-5}
& $n=50$ & $n=100$ & $n=50$ & $n=100$ \\
\midrule
RF-POMO & 2.048 & 3.309 & 2.196 & 3.846 \\
RF-MoE & 2.047 & 3.031 & 2.228 & 3.598 \\
RF-TE & 1.933 & 2.798 & 1.998 & 3.330 \\
CaDA & 1.713 & 2.632 & 1.714 & 2.924 \\
\textbf{SOLID-MVMoE} & \textbf{1.705} & \textbf{2.617} & \textbf{1.694} & \textbf{2.893} \\
\bottomrule
\end{tabular}
\caption{Average optimality gap (\%) in comparison with generalist solvers on seen and
unseen VRP variants, following the evaluation setup of CaDA.}
\label{tab:generalist_comparison}
\end{table}

\subsection{Ablation Studies}
\label{sec:ablation}

We analyze the contribution of each component in SOLID using the average optimality gap (\%) across 16 VRP variants. All experiments are conducted on the POMO-MTL backbone for consistent comparison.

\begin{figure}[t]
    \centering
    \includegraphics[width=\columnwidth]{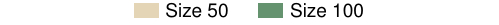}\\
    \subcaptionbox{Gating Mechanism}[0.513\linewidth]{\includegraphics[width=\linewidth]{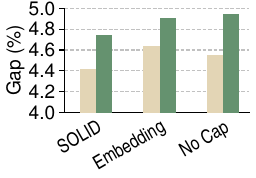}}\hfill
    \subcaptionbox{Structural Components}[0.467\linewidth]{\includegraphics[width=\linewidth]{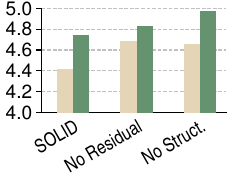}}
    \caption{Ablation study of the SOLID decoder.
(a) Score-level gating vs.\ embedding-level fusion and the effect of removing the cap.
(b) Impact of residual connection and structural bias.
}
    \label{fig:ablation}
\end{figure}

\paragraph{Decoder design.}
Figure~\ref{fig:ablation} evaluates the impact of the decoder architecture, including the gating mechanism and structural components. Appendix~D defines each variant.
Variants that remove or simplify these components degrade performance at both evaluated scales.
In particular, replacing score-level gating with embedding-level fusion and removing the gating cap both lead to worse results, indicating the importance of controlled interaction between local feasibility and global structural signals.
Similarly, removing structural elements such as residual connections further reduces performance, highlighting the role of explicit structural modeling.

\begin{table}[t]
\centering
\small
\setlength{\tabcolsep}{12pt}
\begin{tabular}{lccc}
\toprule
Setting & S$\leftrightarrow$S & S$\leftrightarrow$U & U$\leftrightarrow$U \\
\midrule
Random assignment       & 5.13  & 4.67  & 4.25  \\
Geometric ($k$-means)   & 61.74  & 54.21  & 55.07  \\
SOLID w/o Denoiser      & 35.36 & 34.21 & 34.02 \\
\textbf{SOLID}          & \textbf{45.14} & \textbf{44.82} & \textbf{44.18} \\
\bottomrule
\end{tabular}
\caption{Slot consistency (\%) across seen (S) and unseen (U) VRP variants.
Random and geometric baselines provide random-assignment and geometry-only
references. Bold marks the full SOLID model, not the numerical maximum.}
\label{tab:slot_consistency}
\end{table}

\begin{table}[t]
\centering
\small
\setlength{\tabcolsep}{15pt}
\begin{tabular}{lcc}
\toprule
Slot assignment & Seen & Unseen \\
\midrule
Random                  & 2.045 & 6.391 \\
Geometric ($k$-means)   & 2.038 & 6.328 \\
SOLID w/o Denoiser      & 1.985 & 6.194 \\
\textbf{SOLID}   & \textbf{1.970} & \textbf{5.891} \\
\bottomrule
\end{tabular}
\caption{Downstream optimality gap (\%, avg.) under different slot assignment
schemes, with identical dual-pointer decoder and training protocol.}
\label{tab:slot_downstream}
\end{table}

\paragraph{Slot representations.}
To analyze whether slots encode transferable structure, we measure slot
consistency across VRP variants on fixed instances, where customer locations
and demands remain unchanged and only the constraint information varies
(Table~\ref{tab:slot_consistency}). ``Seen'' denotes VRP variant combinations
observed during training, while ``Unseen'' refers to held-out combinations
evaluated on the same instances. The metric covers customer nodes only and
excludes the depot (Appendix~E). We include two reference baselines: random
slot assignment and a geometric baseline that clusters nodes using k-means on
spatial coordinates alone. Across all settings, SOLID achieves 44--45\%
assignment consistency, well above the random reference, confirming that its
slots capture non-trivial cross-variant structure. Geometric clustering achieves higher raw
consistency than SOLID, as expected. Because it ignores constraints, a purely
geometric partition derives its consistency only from the shared coordinates.
However, this consistency does not guarantee task relevance. The small gap between Seen$\leftrightarrow$Seen
(45.14\%) and Seen$\leftrightarrow$Unseen (44.82\%) suggests SOLID's slots
retain partially stable structural routing patterns under
constraint changes, even for combinations unseen during training. Removing
the auxiliary noise-prediction objective consistently reduces consistency
relative to full SOLID, indicating that the denoising supervision helps
stabilize transferable slot structure. Whether this consistency gap between
SOLID and geometric partitioning is meaningful is tested below.

\paragraph{Downstream impact of slot assignment.}
To evaluate whether learned slot representations provide benefits beyond
simple partitioning, we replace SOLID's Slot Attention module with two
non-learned alternatives: random assignment and geometric $k$-means
clustering on node coordinates, while keeping the dual-pointer decoder
architecture and training protocol unchanged. Each variant is retrained
end-to-end. Table~\ref{tab:slot_downstream} reports the resulting optimality
gap on seen and unseen VRP variants on size 50. Both alternatives consistently
underperform full SOLID, with the largest performance gap on unseen variants.
Although geometric clustering achieves higher slot consistency
(Table~\ref{tab:slot_consistency}), it yields inferior routing performance,
indicating that stable geometric partitions alone are insufficient. In
contrast, SOLID's learned, constraint-aware slots generalize more effectively.
Removing the denoising auxiliary objective similarly
degrades performance, further supporting the regularization role described in
\S\ref{sec:denoising}.

\section{Conclusion}
We introduced SOLID, a capped dual-pointer framework decoupling
local-feasibility and global-structure scoring. Across 16 VRP variants, it
improves its backbones most on unseen constraints. Slot-consistency and
downstream analyses confirm stable and useful slot-level representations.

\section*{Acknowledgments}
This research is funded by the Vietnam National Foundation for Science and Technology Development (NAFOSTED) under grant number 102.01-2025.106 for Huynh Thi Thanh~Binh.

\bibliography{aaai2027}

\onecolumn
\appendix

\section{Experimental Setups for VRP Variants}
\label{sec:setups_vrp_variants}

\begin{figure}[htbp]
    \centering
    \includegraphics[width=\textwidth]{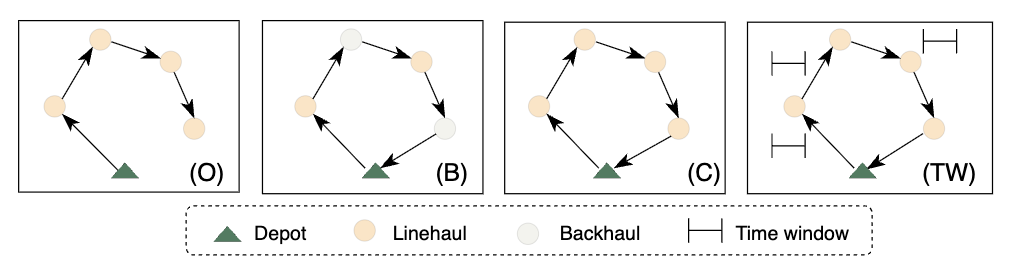}
    \caption{Schematic illustration of representative constraint settings: open routes (O), backhauls (B), capacity-constrained routing (C), and time windows (TW).}
    \label{fig:constraint_schematic}
\end{figure}

Figure~\ref{fig:constraint_schematic} provides a schematic overview of the principal routing constraints used to compose the evaluated VRP variants.

\subsection{Constraint Definitions and Composition of All 16 Variants}
\label{sec:constraint_definitions}

We follow the settings of \citet{kool2018attention}, \citet{kwon2020pomo}, and \citet{gao2023towards}, and details are listed as~follows:

The model is not told which variant it is solving. The active constraints reach it only through the node features
(demand, backhaul flag, and time window), the current state of the vehicle (load, time, route length, and open-route flag),
and the feasibility mask. No limit is imposed on the number of vehicles, and the instances are generated so that they are
feasible. Fleet-limited variants are left to future work.

\noindent\textbf{Capacity (C):} Adopting standard configurations from existing literature~\citep{kool2018attention, kwon2020pomo}, the demand of each node, denoted as $\delta_i$, is drawn from a discrete uniform distribution $\{1, 2, \dots, 9\}$. The maximum vehicle capacity, $Q$, is defined as 40 for instances with $n = 50$ nodes, and 50 for $n = 100$ nodes. Prior to network input, these demands undergo normalization such that $\delta'_i = \delta_i / Q$. Throughout the decoding phase, any node exhibiting a demand that exceeds the vehicle's residual capacity is systematically masked.

\noindent\textbf{Open Route (O):} Incorporating the open route constraint requires no supplementary data generation. Instead, an open route indicator, $o_t = 1$, is activated within the dynamic feature set $D_t$ during decoding. Merging this constraint with others requires careful algorithmic adjustments rather than trivial superposition. Specifically:
\begin{enumerate}
    \item \textit{Combined with Duration Limit (O w. L):} Because the vehicle is not required to return to the depot, the decoding mechanism only masks a candidate node $v_j$ if $l_t + d_{ij} > L$. Here, $l_t$ represents the current route's accumulated length, $d_{ij}$ denotes the Euclidean distance between the current node $v_i$ and the unmasked node $v_j$, and $L$ is the maximum permitted route length. Conversely, in a closed-route scenario, the masking condition would be more restrictive: $l_t + d_{ij} + d_{j0} > L$.
    \item \textit{Combined with Time Windows (O w. TW):} The decoder masks any node $v_j$ where $t_t + d_{ij} > l_j$. In this context, $t_t$ signifies the current operational time (the completion time of service at $v_i$), $d_{ij}$ acts as the travel time (assuming a constant vehicle speed of 1), and $l_j$ is the upper bound of $v_j$'s time window. Without the open route condition, an additional constraint would be enforced: $\max(t_t + d_{ij}, e_j) + s_j + d_{j0} > l_0$, where $e_j$ is the lower bound of $v_j$'s time window, $s_j$ indicates the service duration, and $l_0$ is the depot $v_0$'s closing time.
    \item \textit{Combined with Capacity or Backhaul (O w. C or B):} Given that the depot possesses zero demand, these combinations do not disrupt constraint evaluation during decoding, aside from eliminating the requirement for a final return trip to the depot.
\end{enumerate}

\noindent\textbf{Backhaul (B):} Analogous to the CVRP setup, initial node demands are generated via random sampling from a discrete uniform distribution $\{1, 2, \dots, 9\}$. Subsequently, adopting the methodology of \citet{zhou2024mvmoe}, $20\%$ of the customer pool is randomly designated as backhaul nodes. This study investigates mixed routes comprising both linehaul and backhaul operations, deliberately omitting strict precedence constraints. However, to guarantee the generation of feasible routes by neural solvers, the first customer visited by any vehicle must inherently be a linehaul node, unless the entirety of the unvisited customer set consists exclusively of backhaul nodes.

\noindent\textbf{Duration Limit (L):} In alignment with \citet{zhou2024mvmoe}, the route duration limit (or the maximum permissible travel distance per vehicle), is constrained to $L = 3$. This threshold is calibrated to ensure that the neural solver can reliably discover valid trajectories within the defined $U(0, 1)$ spatial domain.

\noindent\textbf{Time Window (TW):} Following the data-generation protocol
adopted by MVMoE~\citep{zhou2024mvmoe}, which is based on the Solomon
VRPTW setting~\citep{solomon1987algorithms}, the depot's ($v_0$) operational time
window is $[e_0,l_0]=[0,3]$. The service duration at each customer $v_i$ is
fixed at $s_i=0.2$, while the depot has zero service time. Each customer time
window is generated in three steps:
1) A time window center, $\gamma_i$, is sampled from a uniform distribution $U(e_0 + d_{0i}, l_0 - d_{i0} - s_i)$, where $d_{0i} = d_{i0}$ reflects the travel time (or Euclidean distance) between the depot $v_0$ and node $v_i$.
2) The half-width of the time window, $h_i$, is uniformly sampled from the interval $[s_i / 2, l_0 / 3] = [0.1, 1]$.
3) The ultimate time window boundaries $[e_i, l_i]$ are computed as $[\max(e_0, \gamma_i - h_i), \min(l_0, \gamma_i + h_i)]$.

\begin{table}[htbp]
    \centering
    \caption{Detailed descriptions of constraints contained in each problem type. We have 16 VRP tasks in total. The first 6 VRP tasks get involved in training stage and the last 10 tasks are used for zero-shot/few-shot testings.}
    \label{tab:vrp_variants}
    \renewcommand{\arraystretch}{1.15}
    \begin{tabular}{lccccc}
        \toprule
        & Capacity & Open Route & Backhauls & Duration Limit  & Time Window\\
        \midrule
        CVRP     & \checkmark & $\times$   & $\times$   & $\times$   & $\times$   \\
        VRPTW    & \checkmark & $\times$   & $\times$   & $\times$   & \checkmark \\
        OVRP     & \checkmark & \checkmark & $\times$   & $\times$   & $\times$   \\
        VRPL     & \checkmark & $\times$   & $\times$   & \checkmark & $\times$   \\
        VRPB     & \checkmark & $\times$   & \checkmark & $\times$   & $\times$   \\
        OVRPTW   & \checkmark & \checkmark & $\times$   & $\times$   & \checkmark \\
        OVRPB    & \checkmark & \checkmark & \checkmark & $\times$   & $\times$   \\
        OVRPL    & \checkmark & \checkmark & $\times$   & \checkmark & $\times$   \\
        VRPBL    & \checkmark & $\times$   & \checkmark & \checkmark & $\times$   \\
        VRPBTW   & \checkmark & $\times$   & \checkmark & $\times$   & \checkmark \\
        VRPLTW   & \checkmark & $\times$   & $\times$   & \checkmark & \checkmark \\
        OVRPBL   & \checkmark & \checkmark & \checkmark & \checkmark & $\times$   \\
        OVRPBTW  & \checkmark & \checkmark & \checkmark & $\times$   & \checkmark \\
        OVRPLTW  & \checkmark & \checkmark & $\times$   & \checkmark & \checkmark \\
        VRPBLTW  & \checkmark & $\times$   & \checkmark & \checkmark & \checkmark \\
        OVRPBLTW & \checkmark & \checkmark & \checkmark & \checkmark & \checkmark \\
        \bottomrule
    \end{tabular}
\end{table}

\subsection{Instance Generation Procedure}
\label{sec:instance_generation}
For every synthetic instance, the depot and customer coordinates are sampled
independently from the uniform distribution on $[0,1]^2$. Customer demands are
sampled from $\{1,\ldots,9\}$ and normalized by the vehicle capacity $Q$.
Backhaul labels and time windows are then generated according to the rules in
Appendix~\ref{sec:constraint_definitions}. Open-route and duration-limit
variants reuse the same static instances and modify only the feasibility mask.

Training instances are generated online. At each batch, one of the six trained
variants (CVRP, OVRP, VRPB, VRPL, VRPTW, or OVRPTW) is sampled uniformly, and
a fresh batch is drawn for $n\in\{50,100\}$. Evaluation uses 1,000 independently
generated instances for every problem variant and scale. For comparisons
across variants in the slot-consistency study, coordinates, depot locations,
and demands are held fixed while only the active constraint set changes.

\subsection{Solver Baseline Configuration}
\label{sec:solver_baseline_configuration}
Traditional-solver results follow the configurations reported in prior
multi-task VRP studies. HGS is used for CVRP and VRPTW with a limit of 20,000
non-improving iterations. LKH-3 is used for CVRP, OVRP, VRPL, and VRPTW with
10,000 trials. OR-Tools uses parallel cheapest insertion followed by guided
local search, with time limits of 20 seconds for $n=50$ and 40 seconds for
$n=100$. The traditional solvers run on 32 CPU cores. Because the traditional
and neural solvers use different hardware and stopping criteria, their
wall-clock times are not directly comparable.

\subsection{Instance Augmentation}
\label{sec:instance_augmentation}

Let a combinatorial optimization problem admit a transformation that alters its observable representation to the learning model without changing the underlying optimal solution. For vehicle routing problems defined on a 2D Euclidean space, the relative distances between any pair of nodes are strictly invariant under rigid geometric operations such as reflection and rotation. However, due to the representation sensitivity of the neural network (e.g., positional encodings and self-attention modules), feeding symmetrically equivalent but numerically distinct coordinates forces the model to explore disparate regions of the latent solution space.

To systematically exploit this property and augment inference diversity without additional training costs, we employ a symmetry-based instance augmentation strategy. Specifically, after normalizing the spatial coordinates of the depot and customer nodes to the unit square $[0, 1]^2$, an instance can be transformed into 8 symmetric variants. Let the coordinate of a given node be $v = (x, y) \in [0, 1]^2$. The complete set of 8 transformations is defined as:

\begin{equation}
\mathcal{T}(v) = \left\{ (x, y), (1 - x, y), (x, 1 - y), (1 - x, 1 - y), (y, x), (1 - y, x), (y, 1 - x), (1 - y, 1 - x) \right\}
\end{equation}

During the inference phase, each routing instance is expanded by an augmentation factor of $N_{\text{aug}} = 8$. This augmentation is orthogonally combined with our POMO (Policy Optimization with Multiple Optima) rollout strategy. Given $N_{\text{pomo}}$ distinct starting nodes, the model seamlessly constructs $N_{\text{aug}} \times N_{\text{pomo}}$ parallel trajectories for a single problem instance. The trajectory yielding the minimum total routing cost across all augmented variants and start nodes is ultimately selected as the final solution. This zero-shot augmentation significantly improves performance by providing a computationally efficient mechanism to bypass local optima.

\clearpage
\section{Model and Implementation Details}
\label{app:model}

\subsection{Architecture Hyperparameters}
\label{sec:model_architecture_hyperparameters}

SOLID is a backbone-agnostic framework that augments any
attention-based neural VRP solver with three components: a slot
attention module inserted between encoder layers, a dual-pointer
decoder replacing the standard single pointer, and a
noise-prediction auxiliary loss active only during training.
We demonstrate this by instantiating SOLID on two backbones of
different complexity: POMO-MTL~\citep{liu2024multi}, a dense
shared-parameter architecture, and MVMoE~\citep{zhou2024mvmoe}, a
mixture-of-experts architecture. In both cases the SOLID components
are identical. Only the backbone encoder and decoder base differ.

\subsubsection{Implementation Details}
\label{app:impl}

\paragraph{Backbone encoder.}
The backbone encoder follows the architecture of the chosen base
model. For SOLID-POMO-MTL, this is the standard multi-head attention
encoder of~\citet{kool2018attention} with $L = 6$ layers, embedding
dimension $D = 128$, $h = 8$ attention heads, $d_k = 16$, and
feed-forward hidden dimension 512, with dense parameter sharing
across all VRP variants. For SOLID-MVMoE, feed-forward layers at
specified positions are replaced with mixture-of-experts layers
following~\citet{zhou2024mvmoe}, using 4 experts with top-2 routing.
In both cases, the SOLID slot attention module and dual-pointer
decoder are inserted identically without any other changes to the
backbone.

\paragraph{Slot Attention module.}
The slot attention mechanism follows the formulation in the main
paper. We use
$K = 32$ slots, $T_s = 3$ iterative refinement steps, $h = 8$
attention heads, and $d_k = 16$. The learnable initialization
parameters $\boldsymbol{\mu},\boldsymbol{\sigma}\in\mathbb{R}^{K\times D}$
have slot-specific rows and are shared across instances and problem variants.
The module takes the initial encoder representation, including the depot node,
as input and produces
$\mathbf{S} \in \mathbb{R}^{B \times 32 \times 128}$. Slot
representations are then injected into the second half of encoder
layers via cross-attention as described below. At test time, the stochastic
initialization is replaced by the slot-specific means $\boldsymbol{\mu}$, making slot
assignments deterministic and reproducible.

\paragraph{Dual-pointer decoder.}
The dual-pointer decoder follows the formulation in the main
paper. Both the node pointer and slot pointer
use $h = 8$ attention heads with $d_k = 16$. The slot pointer
projection $W_k^{(s)} \in \mathbb{R}^{128 \times 128}$ is a
separate learned matrix that allows the slot pointer to learn a
different node matching criterion from the node pointer. The
score-level gate is a single linear layer mapping
$\mathbb{R}^{D+4} \to \mathbb{R}$ followed by sigmoid activation
capped at $\gamma = 0.3$. The logit clipping constant is
$c_{\mathrm{clip}} = 10$
following~\citet{kool2018attention}. For SOLID-MVMoE, the node
pointer output projection is replaced with a mixture-of-experts
linear layer following the backbone configuration.
Both pointers and the gate receive the full decoder query $\mathbf{q}_t$ (remaining capacity, current time, and route state).
They differ in their keys and values: the node pointer attends over the slot-conditioned node embeddings, whereas the slot
pointer attends over $\mathbf{S}$ and adds the slot--node bias. Feasibility is enforced only by the mask, so SOLID separates
two scoring pathways rather than the information available to them. $P$ is the number of parallel rollouts per instance,
each starting from a different node as in POMO~\citep{kwon2020pomo}. Both backbones use it in the same way.

\paragraph{Denoiser.}
The auxiliary module is a conditional denoising autoencoder, not a diffusion
model. For clean node features $\mathbf{X}$, we sample
$\alpha\sim\mathcal{U}(0,1)$ and
$\boldsymbol{\epsilon}\sim\mathcal{N}(\mathbf{0},\mathbf{I})$, and form
\begin{equation}
    \widetilde{\mathbf{X}}
    =\alpha\mathbf{X}+(1-\alpha)\boldsymbol{\epsilon}.
\end{equation}
The denoiser $\mathrm{Denoise}_\psi$ predicts
$\boldsymbol{\epsilon}$ from $\widetilde{\mathbf{X}}$ and $\alpha$, conditioned
on $\mathbf{S}$. A linear projection first maps the five-dimensional input
features to $D=128$. A sinusoidal embedding of the clean-signal coefficient is then
added to the projected features. Next, a single cross-attention layer
with $h = 4$ heads attends over $\mathbf{S}$, followed by layer
normalization and a residual connection. Fourth, two standard
transformer encoder layers with hidden dimension $D$ and
feed-forward dimension $4D$ process the result, followed by a
linear output head projecting back to dimension 5 to predict
$\hat{\boldsymbol{\epsilon}}$. The module is used only to compute
$\mathcal{L}_{\mathrm{aux}}=
\mathbb{E}\lVert\boldsymbol{\epsilon}-\hat{\boldsymbol{\epsilon}}\rVert_2^2$
during training and is entirely removed at inference.

\paragraph{Training.}
The primary benchmark figure and slot-analysis tables in the main paper use the
compute-matched protocol. All models are trained with the Adam optimizer, learning rate
$1 \times 10^{-4}$, weight decay $1 \times 10^{-6}$, and batch
size 128 for 5,000 epochs with 20,000 randomly generated instances
per epoch, totalling 100 million training instances. The learning
rate is decayed by a factor of 10 over the final 10\% of training.
The auxiliary loss weight is $\lambda = 0.1$ for all SOLID models.
The MoE load-balancing loss coefficient follows the default setting
of~\citet{zhou2024mvmoe}. All experiments are conducted on a single
NVIDIA H100 GPU. The complete training and inference procedures are
given in Algorithms~\ref{alg:training} and~\ref{alg:inference}.

\begin{table}[htbp]
\centering
\caption{Architecture and primary compute-matched protocol used for the
primary benchmark and slot analyses in the main~paper.}
\label{tab:hyperparams}
\small
\begin{tabular}{lcc}
\toprule
Hyperparameter & Value & Applies to \\
\midrule
\multicolumn{3}{l}{\textit{Architecture}} \\
Embedding dim $D$        & 128  & All \\
Encoder layers $L$       & 6    & All \\
Attention heads $h$      & 8    & All \\
QKV dim $d_k$            & 16   & All \\
FF hidden dim            & 512  & All \\
Number of slots $K$      & 32   & SOLID \\
Slot iterations $T_s$    & 3    & SOLID \\
Denoiser layers          & 2    & SOLID \\
Denoiser heads           & 4    & SOLID \\
Clean-signal coefficient $\alpha$ & $\mathcal{U}(0,1)$ & SOLID \\
MoE experts              & 4    & MVMoE backbones \\
MoE top-$k$              & 2    & MVMoE backbones \\
\midrule
\multicolumn{3}{l}{\textit{Training}} \\
Optimizer                & Adam & All \\
Learning rate            & $1\times10^{-4}$ & All \\
Weight decay             & $1\times10^{-6}$ & All \\
Batch size               & 128  & All \\
Epochs                   & 5,000 & All \\
Instances per epoch      & 20,000 & All \\
LR decay factor          & 0.1 at final 10\% & All \\
Aux loss weight $\lambda$ & 0.1 & SOLID \\
Gate cap $\gamma$        & 0.3  & SOLID \\
Logit clipping $c_{\mathrm{clip}}$ & 10 & All \\
\midrule
\multicolumn{3}{l}{\textit{Inference}} \\
Augmentation             & $8\times$ & All \\
Decoding                 & Greedy & All \\
\bottomrule
\end{tabular}
\end{table}

\paragraph{CaDA-style cross-problem comparison.}
The generalist-comparison table in the main paper uses a second protocol following
CaDA~\citep{li2024cada}. Unlike the primary multi-scale training run, this
setting trains separate models for $n=50$ and $n=100$ on all 16 variants.
Each scale therefore receives 30 million generated training instances.
Evaluation uses the 1,000-instance RouteFinder test set for each variant and
scale, with greedy decoding and $8\times$ augmentation. SOLID-MVMoE follows
the data budget and evaluation settings in Table~\ref{tab:cada_protocol}, while
$K=32$, $\lambda=0.1$, and the gate cap $\gamma=0.3$ remain unchanged.
The CaDA and RouteFinder entries are published results rather than reruns, so
this comparison aligns the training-data and evaluation protocols but does
not control implementation, hardware, or model capacity. The controlled
three-seed reruns reported in Table~\ref{tab:three_seed} provide a separate
estimate of training-seed variability.

\begin{table}[htbp]
\centering
\caption{CaDA-style protocol used for the generalist comparison in the
main paper.}
\label{tab:cada_protocol}
\small
\begin{tabular}{ll}
\toprule
Setting & Value \\
\midrule
Training scales & Separate models for $n=50$ and $n=100$ \\
Training variants & All 16 VRP variants \\
Epochs & 300 per scale \\
Instances per epoch & 100,000 \\
Total instances & 30 million per scale \\
Batch size & 256 \\
Optimizer & AdamW \\
Learning rate & $3\times10^{-4}$ \\
Weight decay & $1\times10^{-6}$ \\
LR scheduler & MultiStepLR \\
LR milestones & 270 and 295 \\
LR decay factor & 0.1 \\
Gradient clipping & 1.0 \\
\midrule
Test set & RouteFinder released test set \\
Test instances & 1,000 per variant and scale \\
Decoding & Greedy with $8\times$ augmentation \\
SOLID-specific settings & $K=32$, $\lambda=0.1$, $\gamma=0.3$ \\
\bottomrule
\end{tabular}
\end{table}

\subsection{Three-Seed Variability of Generalist Solvers}
\label{sec:three_seed}
To quantify variability across independent training runs, we rerun CaDA, the
three RouteFinder variants (RF-POMO, RF-MoE, and RF-TE), and SOLID-MVMoE with
three random seeds under the CaDA-style protocol described above.
Table~\ref{tab:three_seed} follows the layout of the generalist-comparison
table in the main paper and reports the mean and standard deviation of the
average optimality gap across the three seeds. For each seed, results are
first averaged over the six seen or ten unseen variants. All models are
evaluated on the same 1,000-instance RouteFinder test set for each variant and
scale, using greedy decoding with $8\times$ augmentation. The standard
deviation therefore measures training-seed variability, not variation across
test instances. We restrict this repeated-seed analysis to the CaDA-style
protocol because repeating the primary 5,000-epoch protocol, in which each run
processes 100 million generated instances, would incur substantially greater
computational cost. The primary-protocol results remain single-seed
comparisons under a shared, compute-matched training setup.

\begin{table}[htbp]
\centering
\caption{Average optimality gap (\%, mean $\pm$ standard deviation) across
three independent training seeds under the CaDA-style protocol.}
\label{tab:three_seed}
\small
\begin{tabular}{lcccc}
\toprule
\multirow{2}{*}{Method} & \multicolumn{2}{c}{Seen} & \multicolumn{2}{c}{Unseen} \\
\cmidrule(lr){2-3}\cmidrule(lr){4-5}
 & $n=50$ & $n=100$ & $n=50$ & $n=100$ \\
\midrule
RF-POMO & $2.051 \pm 0.061$ & $3.316 \pm 0.087$ & $2.192 \pm 0.074$ & $3.851 \pm 0.112$ \\
RF-MoE & $2.042 \pm 0.056$ & $3.035 \pm 0.081$ & $2.225 \pm 0.069$ & $3.596 \pm 0.104$ \\
RF-TE & $1.932 \pm 0.052$ & $2.794 \pm 0.076$ & $2.201 \pm 0.061$ & $3.332 \pm 0.091$ \\
CaDA & $1.711 \pm 0.043$ & $2.635 \pm 0.065$ & $1.708 \pm 0.051$ & $2.927 \pm 0.078$ \\
\textbf{SOLID-MVMoE} & $\mathbf{1.703 \pm 0.048}$ & $\mathbf{2.618 \pm 0.059}$ & $\mathbf{1.692 \pm 0.052}$ & $\mathbf{2.896 \pm 0.071}$ \\
\bottomrule
\end{tabular}
\end{table}

\subsection{Progressive Slot Conditioning: Layer-Injection Details}
\label{sec:progressive_slot_conditioning}
Let $\mathbf{H}^{(0)}=f_{\mathrm{enc}}(\mathbf{X})$ and
$\mathbf{S}=\SlotAttention(\mathbf{H}^{(0)})$. For refinement layer $j$, the
representation passed to the next layer is
\begin{equation}
\widehat{\mathbf{H}}^{(j)}=
\begin{cases}
\mathbf{H}^{(j)}, & j<\lceil L/2\rceil,\\
\mathbf{H}^{(j)}+\mathrm{CrossAttn}
(\mathbf{H}^{(j)},\mathbf{S},\mathbf{S}),
& j\geq\lceil L/2\rceil,
\end{cases}
\end{equation}
followed by
$\mathbf{H}^{(j+1)}=\mathrm{EncoderLayer}_{j+1}
(\widehat{\mathbf{H}}^{(j)})$.
Delaying cross-attention preserves the backbone's early node-level feature
construction and introduces slot structure only after local relations have
formed.

\subsection{Single-Seed Training Protocol Note}
\label{sec:single_seed_protocol}
Under the primary 5,000-epoch protocol, each model is trained once because
every run processes 100 million generated instances and incurs substantial H100
training cost. All compute-matched methods use the same data generator,
optimizer, number of epochs, and evaluation sets, but these primary results do
not estimate variability across independent training seeds. Their reported gaps
are averages over 1,000 test instances and should not be interpreted as
training-seed confidence intervals. Three-seed variability is reported only for
the less expensive CaDA-style protocol in Appendix~\ref{sec:three_seed}.

\subsection{Detailed Algorithm Pseudocode}
\label{sec:pseudocode}

The complete computational graphs for both the training phase (Algorithm \ref{alg:training}) and the zero-shot inference phase (Algorithm \ref{alg:inference}) are formalized below.

\begin{algorithm}[H]
\caption{Training algorithm of SOLID framework}
\label{alg:training}
\begin{algorithmic}[1]
\State \textbf{Input:} Training distribution $\mathcal{D}$, epochs $E$, batch size $B$, POMO size $N_{\text{pomo}}$, auxiliary weight $\lambda$, encoder layers $L$
\State \textbf{Initialize:} Parameters $\Theta = \{\theta_{\text{enc}}, \theta_{\text{dec}}, \psi\}$
\For{$e = 1$ \textbf{to} $E$}
    \For{$b = 1$ \textbf{to} $|\mathcal{D}|/B$}
        \State $\mathcal{B} \sim \text{SampleBatch}(\mathcal{D}, B)$
        \State $X \leftarrow \text{NodeFeatures}(\mathcal{B})$
        \State $H^{(0)} \leftarrow \text{InitialEmbedding}_{\theta_{\text{enc}}}(X)$
        \State $S \leftarrow \text{SlotAttention}_{\theta_{\text{enc}}}(H^{(0)})$ \Comment{computed once}
        \State $\widehat{H}^{(0)} \leftarrow H^{(0)}$
        \For{$j = 1$ \textbf{to} $L$}
            \State $H^{(j)} \leftarrow \text{EncoderLayer}_j(\widehat{H}^{(j-1)})$
            \If{$j \geq \lceil L/2 \rceil$}
                \State $\widehat{H}^{(j)} \leftarrow H^{(j)} + \text{CrossAttn}(H^{(j)}, S, S)$
            \Else
                \State $\widehat{H}^{(j)} \leftarrow H^{(j)}$
            \EndIf
        \EndFor
        \State $\widetilde{H}_{\text{nodes}} \leftarrow \widehat{H}^{(L)}$
        \State $\alpha \sim \mathcal{U}(0,1), \quad \epsilon \sim \mathcal{N}(0, \mathbf{I})$
        \State $\widetilde{X} \leftarrow \alpha X+(1-\alpha)\epsilon$
        \State $\mathcal{L}_{\text{aux}} \leftarrow
        \|\epsilon-\mathrm{Denoise}_\psi(\widetilde{X},\alpha\mid S)\|_2^2$
        \State $\mathcal{L}_{\text{MoE}} \leftarrow
        \text{backbone load-balancing loss for MVMoE models, and }0\text{ otherwise}$
        \State Initialize states $s_{i,1}$ with $N_{\text{pomo}}$ start nodes $\forall i \in \{1, \dots, B\}$
        \While{$\exists s_{i,t}$ not terminated}
            \State $q_t \leftarrow \text{DecoderQuery}(s_t)$
            \State $u^{\text{node}}_t \leftarrow \text{NodePointer}(q_t, \widetilde{H}_{\text{nodes}})$
            \State $u^{\text{slot}}_t \leftarrow \text{SlotPointer}(q_t, \widetilde{H}_{\text{nodes}}, S)$
            \State $\beta_t \leftarrow \gamma \cdot \sigma(g(\mathbf{q}_t))$
            \State $\ell_t \leftarrow \beta_t c_{\mathrm{clip}}\tanh(u^{\text{slot}}_t/\sqrt{D}) + (1 - \beta_t) c_{\mathrm{clip}}\tanh(u^{\text{node}}_t/\sqrt{D})$
            \State $P_\Theta(a_t | s_t) \leftarrow \text{Softmax}(\ell_t + \mathcal{M}_t)$
            \State $a_t \sim P_\Theta(\cdot | s_t)$
            \State $s_{t+1} \leftarrow \text{EnvStep}(s_t, a_t)$
        \EndWhile
        \State $\bar{C}_i \leftarrow \frac{1}{N_{\text{pomo}}} \sum_{j=1}^{N_{\text{pomo}}} C(\pi_i^j) \quad \forall i$
        \State $\mathcal{L}_{\text{RL}} \leftarrow \frac{1}{B \cdot N_{\text{pomo}}} \sum_{i=1}^B \sum_{j=1}^{N_{\text{pomo}}} \left[ (C(\pi_i^j) - \bar{C}_i) \sum_t \log P_\Theta(a_{i,t}^j | s_{i,t}^j) \right]$
        \State $\nabla J(\Theta) \leftarrow \nabla_\Theta \big(
        \mathcal{L}_{\text{RL}} + \lambda \, \mathcal{L}_{\text{aux}}
        + \mathcal{L}_{\text{MoE}} \big)$
        \State $\Theta \leftarrow \text{Adam}(\Theta, \nabla J(\Theta))$
    \EndFor
\EndFor
\State \textbf{Output:} The parameters of the well-trained model $\Theta$
\end{algorithmic}
\end{algorithm}

\begin{algorithm}[H]
\caption{Zero-shot inference algorithm of SOLID framework}
\label{alg:inference}
\begin{algorithmic}[1]
\State \textbf{Input:} Unseen instance $\mathcal{I}$, trained model $\Theta$, augmentation factor $N_{\text{aug}}=8$, encoder layers $L$
\State $\mathcal{I}_{\text{aug}} \leftarrow \{ \mathcal{T}_k(\mathcal{I}) \}_{k=1}^{N_{\text{aug}}}$ \Comment{$\mathcal{T}_k$ denotes geometric transformations}
\State $X \leftarrow \text{NodeFeatures}(\mathcal{I}_{\text{aug}})$
\State $H^{(0)} \leftarrow \text{InitialEmbedding}_{\theta_{\text{enc}}}(X)$
\State $S \leftarrow \text{SlotAttention}_{\theta_{\text{enc}}}(H^{(0)})$
\State $\widehat{H}^{(0)} \leftarrow H^{(0)}$
\For{$j = 1$ \textbf{to} $L$}
    \State $H^{(j)} \leftarrow \text{EncoderLayer}_j(\widehat{H}^{(j-1)})$
    \If{$j \geq \lceil L/2 \rceil$}
        \State $\widehat{H}^{(j)} \leftarrow H^{(j)} + \text{CrossAttn}(H^{(j)}, S, S)$
    \Else
        \State $\widehat{H}^{(j)} \leftarrow H^{(j)}$
    \EndIf
\EndFor
\State $\widetilde{H}_{\text{nodes}} \leftarrow \widehat{H}^{(L)}$
\State Initialize states $s_1$ with $N_{\text{pomo}}$ start nodes $\forall \mathcal{I}_k \in \mathcal{I}_{\text{aug}}$
\State $N_{\text{total}} \leftarrow N_{\text{aug}} \times N_{\text{pomo}}$
\While{$\exists s_t$ not terminated in $N_{\text{total}}$ trajectories}
    \State $q_t \leftarrow \text{DecoderQuery}(s_t)$
    \State $u^{\text{node}}_t \leftarrow \text{NodePointer}(q_t, \widetilde{H}_{\text{nodes}})$
    \State $u^{\text{slot}}_t \leftarrow \text{SlotPointer}(q_t, \widetilde{H}_{\text{nodes}}, S)$
    \State $\beta_t \leftarrow \gamma \cdot \sigma(g(\mathbf{q}_t))$
    \State $\ell_t \leftarrow \beta_t c_{\mathrm{clip}}\tanh(u^{\text{slot}}_t/\sqrt{D}) + (1 - \beta_t) c_{\mathrm{clip}}\tanh(u^{\text{node}}_t/\sqrt{D})$
    \State $a_t \leftarrow \arg\max \left( \ell_t + \mathcal{M}_t \right)$
    \State $s_{t+1} \leftarrow \text{EnvStep}(s_t, a_t)$
\EndWhile
\State $C(\pi_i) \leftarrow \text{Cost}(\pi_i) \quad \forall i \in \{1, \dots, N_{\text{total}}\}$
\State \textbf{Output:} The optimal routing trajectory $\pi^* \leftarrow \arg\min_i C(\pi_i)$
\end{algorithmic}
\end{algorithm}

\clearpage
\section{Extended Main Results}
\label{sec:extended_main_results}

\subsection{Results on the CVRPLIB Set-X Benchmark}

We evaluate our methods on the classical CVRPLIB Set-X benchmark~\citep{uchoa2017new}, which consists of large-scale CVRP instances with up to 250 customers in this subset. The optimal solutions (Opt) are taken from the official CVRPLIB repository. We report the objective value (Obj) and percentage gap relative to the optimal solution (Gap) in Table~\ref{tab:cvrp_lib_set_x}. In the instance naming convention (e.g., X-n209-k16), n denotes the number of nodes (including the depot), while k indicates the number of vehicles in the best-known or optimal solution.

We observe that SOLID-POMO-MTL outperforms Mixed-POMO-MTL on the majority of instances in terms of percentage gap. In particular, SOLID-POMO-MTL achieves a lower gap on many large-scale instances (e.g., X-n181-k23, X-n209-k16, X-n219-k73, and X-n228-k23), indicating better generalization to more complex routing structures.

\begin{table*}[ht]
\centering
\caption{Results on CVRPLIB Set-X.}
\label{tab:cvrp_lib_set_x}
\footnotesize
\setlength{\tabcolsep}{2.2pt}
\begin{tabular}{lc cc cc cc cc}
\toprule
\multirow{2}{*}{Instance} & \multirow{2}{*}{Opt}
& \multicolumn{2}{c}{POMO-MTL}
& \multicolumn{2}{c}{MVMoE}
& \multicolumn{2}{c}{Mixed-POMO-MTL}
& \multicolumn{2}{c}{SOLID-POMO-MTL} \\
\cmidrule(lr){3-4} \cmidrule(lr){5-6} \cmidrule(lr){7-8} \cmidrule(lr){9-10}
 &  & Obj & Gap & Obj & Gap & Obj & Gap & Obj & Gap \\
\midrule
X-n101-k25 & 27591 & 32482 & 17.727\% & 29361 & 6.451\% & 29676 & 7.557\% & \textbf{28943} & \textbf{4.900\%} \\
X-n106-k14 & 26362 & 27369 & 3.820\% & 27278 & 3.475\% & \textbf{27630} & \textbf{4.810\%} & 27821 & 5.534\% \\
X-n110-k13 & 14971 & 15151 & 1.202\% & 15089 & 0.788\% & \textbf{15226} & \textbf{1.703\%} & 15258 & 1.917\% \\
X-n115-k10 & 12747 & 14785 & 15.988\% & 13847 & 8.629\% & 13328 & 4.558\% & \textbf{13233} & \textbf{3.813\%} \\
X-n120-k6 & 13332 & 13931 & 4.493\% & 14089 & 5.678\% & 14039 & 5.303\% & \textbf{13678} & \textbf{2.595\%} \\
X-n125-k30 & 55539 & 60687 & 9.269\% & 58944 & 6.131\% & 59642 & 7.388\% & \textbf{58724} & \textbf{5.735\%} \\
X-n129-k18 & 28940 & 30332 & 4.810\% & 29802 & 2.979\% & 29476 & 1.852\% & \textbf{29437} & \textbf{1.717\%} \\
X-n134-k13 & 10916 & 11581 & 6.092\% & 11353 & 4.003\% & \textbf{11298} & \textbf{3.499\%} & 11545 & 5.762\% \\
X-n139-k10 & 13590 & 13911 & 2.362\% & 13825 & 1.729\% & \textbf{13760} & \textbf{1.251\%} & 13807 & 1.597\% \\
X-n143-k7 & 15700 & 16660 & 6.115\% & 16125 & 2.707\% & \textbf{16070} & \textbf{2.357\%} & 16110 & 2.611\% \\
X-n148-k46 & 43448 & 50782 & 16.880\% & 46758 & 7.618\% & 47157 & 8.537\% & \textbf{45754} & \textbf{5.307\%} \\
X-n153-k22 & 21220 & 26237 & 23.643\% & 23793 & 12.125\% & \textbf{23392} & \textbf{10.236\%} & 23421 & 10.372\% \\
X-n157-k13 & 16876 & 17510 & 3.757\% & 17650 & 4.586\% & 18444 & 9.291\% & \textbf{17601} & \textbf{4.296\%} \\
X-n162-k11 & 14138 & 14720 & 4.117\% & 14654 & 3.650\% & \textbf{14588} & \textbf{3.183\%} & 14703 & 3.996\% \\
X-n167-k10 & 20557 & 21399 & 4.096\% & 21340 & 3.809\% & \textbf{21141} & \textbf{2.841\%} & 21208 & 3.167\% \\
X-n172-k51 & 45607 & 56385 & 23.632\% & 51292 & 12.465\% & 48815 & 7.034\% & \textbf{48370} & \textbf{6.058\%} \\
X-n176-k26 & 47812 & 57637 & 20.549\% & 55520 & 16.121\% & 52593 & 10.000\% & \textbf{51809} & \textbf{8.360\%} \\
X-n181-k23 & 25569 & 26219 & 2.542\% & 26258 & 2.695\% & 27552 & 7.755\% & \textbf{26190} & \textbf{2.429\%} \\
X-n186-k15 & 24145 & 25000 & 3.541\% & 25182 & 4.295\% & 24900 & 3.127\% & \textbf{24758} & \textbf{2.539\%} \\
X-n190-k8 & 16980 & 18113 & 6.673\% & 18327 & 7.933\% & 18593 & 9.499\% & \textbf{18165} & \textbf{6.979\%} \\
X-n195-k51 & 44225 & 54090 & 22.306\% & 49984 & 13.022\% & 48689 & 10.094\% & \textbf{46934} & \textbf{6.125\%} \\
X-n200-k36 & 58578 & 61654 & 5.251\% & 61530 & 5.039\% & 61844 & 5.575\% & \textbf{61186} & \textbf{4.452\%} \\
X-n209-k16 & 30656 & 32011 & 4.420\% & 32033 & 4.492\% & 31828 & 3.823\% & \textbf{31809} & \textbf{3.806\%} \\
X-n219-k73 & 117595 & 119887 & 1.949\% & 121046 & 2.935\% & 125002 & 6.299\% & \textbf{119304} & \textbf{1.453\%} \\
X-n228-k23 & 25742 & 33091 & 28.549\% & 31054 & 20.636\% & 29244 & 13.604\% & \textbf{27990} & \textbf{8.733\%} \\
X-n237-k14 & 27042 & 28472 & 5.288\% & 28550 & 5.577\% & 28850 & 6.686\% & \textbf{28082} & \textbf{3.846\%} \\
X-n247-k50 & 37274 & 45065 & 20.902\% & 43673 & 17.167\% & \textbf{41142} & \textbf{10.377\%} & 41903 & 12.419\% \\
X-n251-k28 & 38684 & 40614 & 4.989\% & 41022 & 6.044\% & 40792 & 5.449\% & \textbf{40282} & \textbf{4.131\%} \\
\midrule
Average Gap & & & 9.820\% & & 6.884\% & & 6.203\% & & \textbf{4.809\%} \\
\bottomrule
\end{tabular}
\end{table*}

\subsection{Results on the VRPTW Solomon Benchmark}

We report additional results on the Solomon VRPTW benchmark~\citep{solomon1987algorithms} in Table~\ref{tab:vrptw_lib_set_solomon}. Overall, SOLID-POMO-MTL with 32 slots achieves the lowest average gap of $16.11\%$, improving upon the $17.84\%$ of Mixed-POMO-MTL by 1.73 percentage points. SOLID-POMO-MTL shows clear improvements on a substantial subset of instances, including several harder cases in the lower part of the table. Performance nevertheless remains less consistent on a few instances, leaving room for further improvement on the most challenging Solomon cases.

\begin{table*}[ht]
\centering
\caption{Results on the VRPTW Solomon benchmark. Instance labels follow the standard Solomon
naming convention. Bold values indicate the better (lower) objective per instance.}
\label{tab:vrptw_lib_set_solomon}
\footnotesize
\setlength{\tabcolsep}{2.2pt}
\begin{tabular}{lc cc cc cc cc}
\toprule
\multirow{2}{*}{Instance} & \multirow{2}{*}{Opt}
& \multicolumn{2}{c}{POMO-MTL}
& \multicolumn{2}{c}{MVMoE}
& \multicolumn{2}{c}{Mixed-POMO-MTL}
& \multicolumn{2}{c}{SOLID-POMO-MTL} \\
\cmidrule(lr){3-4} \cmidrule(lr){5-6} \cmidrule(lr){7-8} \cmidrule(lr){9-10}
 &  & Obj & Gap & Obj & Gap & Obj & Gap & Obj & Gap \\
\midrule
R101 & 1637.7 & 1821.2 & 11.205\% & \textbf{1798.1} & \textbf{9.794\%} & 1862.3 & 13.714\% & 1842.7 & 12.518\% \\
R102 & 1466.6 & 1596.0 & 8.823\% & 1572.0 & 7.187\% & 1634.1 & 11.422\% & \textbf{1558.6} & \textbf{6.273\%} \\
R103 & 1208.7 & \textbf{1327.3} & \textbf{9.812\%} & 1328.2 & 9.887\% & 1374.1 & 13.687\% & 1329.1 & 9.961\% \\
R104 & 971.5 & \textbf{1120.7} & \textbf{15.358\%} & 1124.8 & 15.780\% & 1134.4 & 16.767\% & 1141.8 & 17.530\% \\
R105 & 1355.3 & 1514.6 & 11.754\% & \textbf{1479.4} & \textbf{9.157\%} & 1569.7 & 15.818\% & 1528.3 & 12.765\% \\
R106 & 1234.6 & 1380.5 & 11.818\% & 1362.4 & 10.352\% & 1413.4 & 14.480\% & \textbf{1356.5} & \textbf{9.874\%} \\
R107 & 1064.6 & 1209.3 & 13.592\% & 1182.1 & 11.037\% & 1230.2 & 15.556\% & \textbf{1180.5} & \textbf{10.887\%} \\
R108 & 932.1 & 1061.8 & 13.915\% & 1023.2 & 9.774\% & 1063.0 & 14.046\% & \textbf{1020.6} & \textbf{9.495\%} \\
R109 & 1146.9 & 1265.7 & 10.358\% & 1255.6 & 9.478\% & 1258.2 & 9.704\% & \textbf{1254.3} & \textbf{9.364\%} \\
R110 & 1068.0 & 1171.4 & 9.682\% & 1185.7 & 11.021\% & 1213.2 & 13.593\% & \textbf{1167.8} & \textbf{9.345\%} \\
R111 & 1048.7 & 1211.5 & 15.524\% & 1176.1 & 12.148\% & 1189.8 & 13.453\% & \textbf{1170.9} & \textbf{11.653\%} \\
R112 & 948.6 & 1057.0 & 11.427\% & 1045.2 & 10.183\% & 1097.3 & 15.676\% & \textbf{1042.6} & \textbf{9.909\%} \\
RC101 & 1619.8 & 1833.3 & 13.181\% & 1774.4 & 9.544\% & 1882.7 & 16.231\% & \textbf{1770.4} & \textbf{9.297\%} \\
RC102 & 1457.4 & 1546.1 & 6.086\% & 1544.5 & 5.976\% & 1616.4 & 10.907\% & \textbf{1540.2} & \textbf{5.681\%} \\
RC103 & 1258.0 & 1396.2 & 10.986\% & 1402.5 & 11.486\% & 1403.0 & 11.526\% & \textbf{1380.1} & \textbf{9.706\%} \\
RC104 & 1132.3 & 1271.7 & 12.311\% & 1265.4 & 11.755\% & \textbf{1252.6} & \textbf{10.628\%} & \textbf{1250.3} & \textbf{10.421\%} \\
RC105 & 1513.7 & 1644.9 & 8.668\% & 1635.5 & 8.047\% & 1660.1 & 8.382\% & \textbf{1616.7} & \textbf{6.805\%} \\
RC106 & 1372.7 & 1552.8 & 13.120\% & 1505.0 & 9.638\% & 1497.2 & 9.072\% & \textbf{1488.2} & \textbf{8.414\%} \\
RC107 & 1207.8 & 1384.8 & 14.655\% & 1351.6 & 11.906\% & \textbf{1330.8} & \textbf{10.180\%} & 1365.7 & 13.073\% \\
RC108 & 1114.2 & 1274.4 & 14.378\% & \textbf{1254.2} & \textbf{12.565\%} & 1273.9 & 14.332\% & 1288.3 & 15.626\% \\
RC201 & 1261.8 & 1761.1 & 39.570\% & 1577.3 & 25.004\% & 1595.3 & 26.428\% & \textbf{1516.8} & \textbf{20.209\%} \\
RC202 & 1092.3 & 1486.2 & 36.062\% & 1616.5 & 47.990\% & 1416.4 & 29.672\% & \textbf{1410.5} & \textbf{29.131\%} \\
RC203 & 923.7 & 1360.4 & 47.277\% & 1473.5 & 59.521\% & \textbf{1223.3} & \textbf{32.433\%} & 1317.4 & 42.622\% \\
RC204 & 783.5 & 1331.7 & 69.968\% & 1286.6 & 64.212\% & 1103.8 & 40.887\% & \textbf{1075.3} & \textbf{37.243\%} \\
RC205 & 1154.0 & 1539.2 & 33.380\% & 1537.7 & 33.250\% & 1365.2 & 18.301\% & \textbf{1321.7} & \textbf{14.532\%} \\
RC206 & 1051.1 & 1472.6 & 40.101\% & 1468.9 & 39.749\% & 1239.7 & 17.939\% & \textbf{1228.6} & \textbf{16.887\%} \\
RC207 & 962.9 & 1375.7 & 42.870\% & 1442.0 & 49.756\% & \textbf{1264.7} & \textbf{31.345\%} & 1285.1 & 33.461\% \\
RC208 & 776.1 & 1185.6 & 52.764\% & \textbf{1107.4} & \textbf{42.688\%} & 1113.0 & 43.407\% & 1151.9 & 48.422\% \\
\midrule
Average Gap & & & 21.380\% & & 20.317\% & & 17.84\% & & \textbf{16.11\%} \\
\bottomrule
\end{tabular}
\end{table*}

\subsection{Scalability Beyond $n=100$}
\label{sec:scalability_beyond_100}
The controlled synthetic evaluation in the main paper is limited to
$n\in\{50,100\}$. The CVRPLIB results above provide an additional transfer
test on instances with more than 100 customers, but they differ from the
synthetic protocol in both distribution and constraint composition. We
therefore treat them as evidence of scale transfer rather than as a controlled
scaling law. On the larger Set-X instances with 500 to 1,000 customers,
SOLID-POMO-MTL has an average gap of $14.89\%$, against the $16.61\%$ and
$26.05\%$ reported for Mixed-POMO-MTL and MVMoE in their papers. No claim is
made about performance or memory scaling beyond that range.

\subsection{Comparison with Mixed-MVMoE and Recent Generalist Solvers}
\label{sec:recent_solvers}
Averaged over both scales of the primary benchmark figure in the main paper,
SOLID-MVMoE has a mean gap of $2.098\%$ on the seen and $5.599\%$ on the unseen
settings, against $2.115\%$ and $5.696\%$ for Mixed-MVMoE, the strongest
compute-matched baseline. It has the lower gap in 27 of the 32 settings and ties
in one. The difference on the seen settings is within the seed variation
reported in Appendix~\ref{sec:three_seed} (Wilcoxon signed-rank test,
$p=0.052$), whereas the difference on the unseen settings is more consistent
($p=0.001$). At inference SOLID-MVMoE has $7.6\%$ more parameters than its
backbone (Appendix~\ref{sec:parameter_matched_ablation}).

Table~\ref{tab:recent_solvers} adds three recent generalist solvers at $n=100$.
The Scale-Net~\citep{liu2026scale} entries are the published numbers,
URS~\citep{zhou2025urs} is retrained under our primary protocol, and
SHIELD~\citep{goh2025shield} is our own implementation following the paper,
because its code is not released.

\begin{table}[htbp]
\centering
\caption{Average optimality gap (\%) at $n=100$ on the six seen and ten unseen
variants for recent generalist solvers.}
\label{tab:recent_solvers}
\begin{tabular}{lcc}
\toprule
Model & Seen & Unseen \\
\midrule
SHIELD & 2.473 & 5.733 \\
URS & 2.391 & 5.784 \\
Scale-Net & 2.381 & 5.616 \\
SOLID-MVMoE & \textbf{2.369} & \textbf{5.611} \\
\bottomrule
\end{tabular}
\end{table}

\clearpage
\section{Ablation Definitions and Mathematical Rationale}
\label{sec:ablation_numeric}

\subsection{Score-Level Gating vs. Embedding-Level Fusion}
\label{sec:gating_vs_embedding_fusion}
Let $\mathbf{u}^{\mathrm{node}}_t,\mathbf{u}^{\mathrm{slot}}_t
\in\mathbb{R}^{B\times P\times N}$ denote the two pointer-score tensors. SOLID
combines them after each pointer has formed its own node-ranking criterion:
\begin{equation}
\boldsymbol{\ell}_t=
\beta_t c_{\mathrm{clip}}\tanh
\!\left(\frac{\mathbf{u}^{\mathrm{slot}}_t}{\sqrt D}\right)
+(1-\beta_t)c_{\mathrm{clip}}\tanh
\!\left(\frac{\mathbf{u}^{\mathrm{node}}_t}{\sqrt D}\right).
\label{eq:appendix_score_fusion}
\end{equation}
The embedding-fusion ablation instead mixes the pointer contexts before node
scoring:
\begin{equation}
\mathbf{r}^{\mathrm{emb}}_t=\beta_t\mathbf{r}^{\mathrm{slot}}_t
+(1-\beta_t)\mathbf{r}^{\mathrm{node}}_t,\qquad
\boldsymbol{\ell}^{\mathrm{emb}}_t=f_{\mathrm{ptr}}
(\mathbf{q}_t,\mathbf{r}^{\mathrm{emb}}_t,\mathbf{H}).
\end{equation}
This variant forces both signals through a shared final scoring function, so
changes in one representation can alter the matching criterion used by the
other. Score-level fusion preserves two independently learned rankings and
restricts their interaction to the scalar gate. This is the mathematical
difference tested by the ``embedding fusion'' ablation in the main-paper
figure.

\subsection{Effect of Removing the Gating Cap $\gamma$}
\label{sec:gating_cap_ablation}
The capped gate is
\begin{equation}
\beta_t=\gamma\,\operatorname{sigmoid}(g(\mathbf{q}_t)),
\qquad 0\leq\beta_t\leq\gamma,
\end{equation}
with $\gamma=0.3$. Removing the cap replaces this expression with
$\beta_t=\operatorname{sigmoid}(g(\mathbf{q}_t))$. From
Equation~\ref{eq:appendix_score_fusion}, the sensitivity of the fused score to
the slot score is bounded elementwise by
\begin{equation}
\left|\frac{\partial\boldsymbol{\ell}_t}
{\partial\mathbf{u}^{\mathrm{slot}}_t}\right|
=\frac{\beta_t c_{\mathrm{clip}}}{\sqrt D}
\operatorname{sech}^2
\!\left(\frac{\mathbf{u}^{\mathrm{slot}}_t}{\sqrt D}\right)
\leq\frac{\gamma c_{\mathrm{clip}}}{\sqrt D}.
\end{equation}
Thus, the cap bounds both the slot contribution and the gradient transmitted
through it. Without the cap, early noisy slot scores may receive nearly full
weight, which is the instability isolated by this ablation.

\subsection{Residual Connection and Structural-Bias Ablation}
\label{sec:residual_structural_ablation}
Let $\mathbf{r}^{\mathrm{slot}}_t$ be the context returned by the slot pointer.
The full slot query retains the current routing state through
\begin{equation}
\mathbf{q}^{\mathrm{slot}}_t
=\mathbf{q}_t+W_r\mathbf{r}^{\mathrm{slot}}_t,
\end{equation}
and its node scores include a structural compatibility term:
\begin{equation}
u^{\mathrm{slot}}_{t,i}
=\frac{\langle W_q\mathbf{q}^{\mathrm{slot}}_t,
W_k\mathbf{h}_i\rangle}{\sqrt D}
+b_{t,i}^{\mathrm{struct}}.
\end{equation}
The no-residual variant removes $\mathbf{q}_t$, testing whether global slot
context alone retains sufficient local state. The no-structural-bias variant
sets $b_{t,i}^{\mathrm{struct}}=0$, testing whether the benefit comes from the
learned slot--node relation rather than merely from additional attention
capacity.

\subsection{Parameter-Matched Control Protocol}
\label{sec:parameter_matched_ablation}
To distinguish structural benefit from additional capacity, the appropriate
control widens the backbone without adding slots until
\begin{equation}
\left|P_{\mathrm{wide}}-P_{\mathrm{SOLID}}\right|
/P_{\mathrm{SOLID}}\leq\varepsilon,
\end{equation}
for a small matching tolerance $\varepsilon$. Both models must then use the
same data, optimizer, training instances, and decoding procedure. This control
is evaluated at $n=50$ on all 16 variants. The widened POMO-MTL baseline
changes only the backbone width needed to match SOLID-POMO's total parameter
count. It does not use slots, the dual-pointer decoder, or the auxiliary
noise-prediction objective. Table~\ref{tab:param_matched} reports the resulting
comparison. Averaged over the 16 variants, Wide POMO-MTL has a gap of $4.564\%$
against $4.421\%$ for SOLID-POMO, so the gain is not explained by the
additional capacity alone.

Tables~\ref{tab:param_model} and~\ref{tab:param_module} report model-level
totals and the module-level breakdown, respectively. We count unique trainable
scalars, count shared weights once, and exclude optimizer states and
non-trainable buffers. The training total includes the denoiser, whereas the
inference total excludes it because the denoising branch is discarded after
training. Wide POMO-MTL is matched to SOLID-POMO's total training-time
parameter count, providing a conservative capacity control. Here, training
overhead is computed from the full training-time parameter count, while
inference overhead is computed from the deployed parameter count after removing
training-only modules. The latter is a model-size proxy rather than a direct
wall-clock latency measurement.

\begin{table}[htbp]
\centering
\caption{Model-level parameter comparison. Training and inference parameter
overheads are calculated separately relative to POMO-MTL. These values measure
model size rather than wall-clock latency.}
\label{tab:param_model}
\small
\begin{tabular}{lcccc}
\toprule
Method & Training params & Inference params & Training overhead & Inference overhead \\
\midrule
POMO-MTL & 1.87M & 1.87M & 0.0\% & 0.0\% \\
Wide POMO-MTL & 2.41M & 2.41M & 28.9\% & 28.9\% \\
\textbf{SOLID-POMO} & 2.41M & 2.18M & 28.9\% & 16.6\% \\
\bottomrule
\end{tabular}
\end{table}

\begin{table}[htbp]
\centering
\caption{Module-level parameter breakdown of SOLID-POMO.}
\label{tab:param_module}
\small
\begin{tabular}{lcc}
\toprule
Component & Parameters & Used at inference \\
\midrule
Backbone encoder & 1.74M & Yes \\
Node pointer & 0.13M & Yes \\
Slot Attention & 0.08M & Yes \\
Progressive slot conditioning & 0.12M & Yes \\
Slot pointer & 0.05M & Yes \\
Gating network & 0.06M & Yes \\
Denoiser & 0.23M & No \\
\midrule
Total training & 2.41M & -- \\
Total inference & 2.18M & -- \\
\bottomrule
\end{tabular}
\end{table}

\begin{table}[htbp]
\centering
\caption{Optimality gap (\%) for the parameter-matched comparison at $n=50$.
Wide POMO-MTL and SOLID-POMO use the same training and evaluation protocol.}
\label{tab:param_matched}
\small
\begin{tabular}{lcccccc}
\toprule
\multicolumn{7}{c}{\textbf{Seen variants}} \\
\midrule
Method & CVRP & VRPTW & OVRP & VRPL & VRPB & OVRPTW \\
\midrule
Wide POMO-MTL & 0.974\% & 3.611\% & 2.617\% & 0.172\% & 1.648\% & 3.403\% \\
\textbf{SOLID-POMO} & \textbf{0.958\%} & \textbf{3.472\%} & \textbf{2.495\%} & \textbf{0.135\%} & \textbf{1.567\%} & \textbf{3.194\%} \\
\midrule
\multicolumn{7}{c}{\textbf{Unseen variants}} \\
\midrule
Method & OVRPB & OVRPL & VRPBL & VRPBTW & VRPLTW & \\
\midrule
Wide POMO-MTL & 6.407\% & 2.694\% & 1.952\% & 8.817\% & 2.559\% & \\
\textbf{SOLID-POMO} & \textbf{5.989\%} & \textbf{2.543\%} & \textbf{1.904\%} & \textbf{8.703\%} & \textbf{2.512\%} & \\
\midrule
\multicolumn{7}{c}{\textbf{Unseen variants (continued)}} \\
\midrule
Method & OVRPBL & OVRPBTW & OVRPLTW & VRPBLTW & OVRPBLTW & \\
\midrule
Wide POMO-MTL & 6.184\% & 9.591\% & 3.601\% & 9.006\% & 9.788\% & \\
\textbf{SOLID-POMO} & \textbf{5.997\%} & \textbf{9.339\%} & \textbf{3.401\%} & \textbf{8.986\%} & \textbf{9.534\%} & \\
\bottomrule
\end{tabular}
\end{table}

Table~\ref{tab:efficiency} complements the parameter counts with a measured
inference time, for 1,000 instances at $n=100$ with greedy decoding and
$8\times$ augmentation. SOLID adds $16.6\%$ parameters to POMO-MTL and $7.6\%$
to MVMoE at inference, and 1--3\,ms per instance.

\begin{table}[htbp]
\centering
\caption{Parameters at inference, and time per 1,000 instances at $n=100$ (range
over the 16 variants).}
\label{tab:efficiency}
\begin{tabular}{lcc}
\toprule
 & Backbone & SOLID \\
\midrule
Parameters, POMO-MTL & 1.87M & 2.18M \\
Parameters, MVMoE & 3.91M & 4.21M \\
Time per 1,000 instances & 12--16\,s & 15--18\,s \\
\bottomrule
\end{tabular}
\end{table}

\subsection{Training Convergence on Seen Variants}
\label{sec:training_convergence}
\begin{figure}[htbp]
    \centering
    \includegraphics[width=\textwidth]{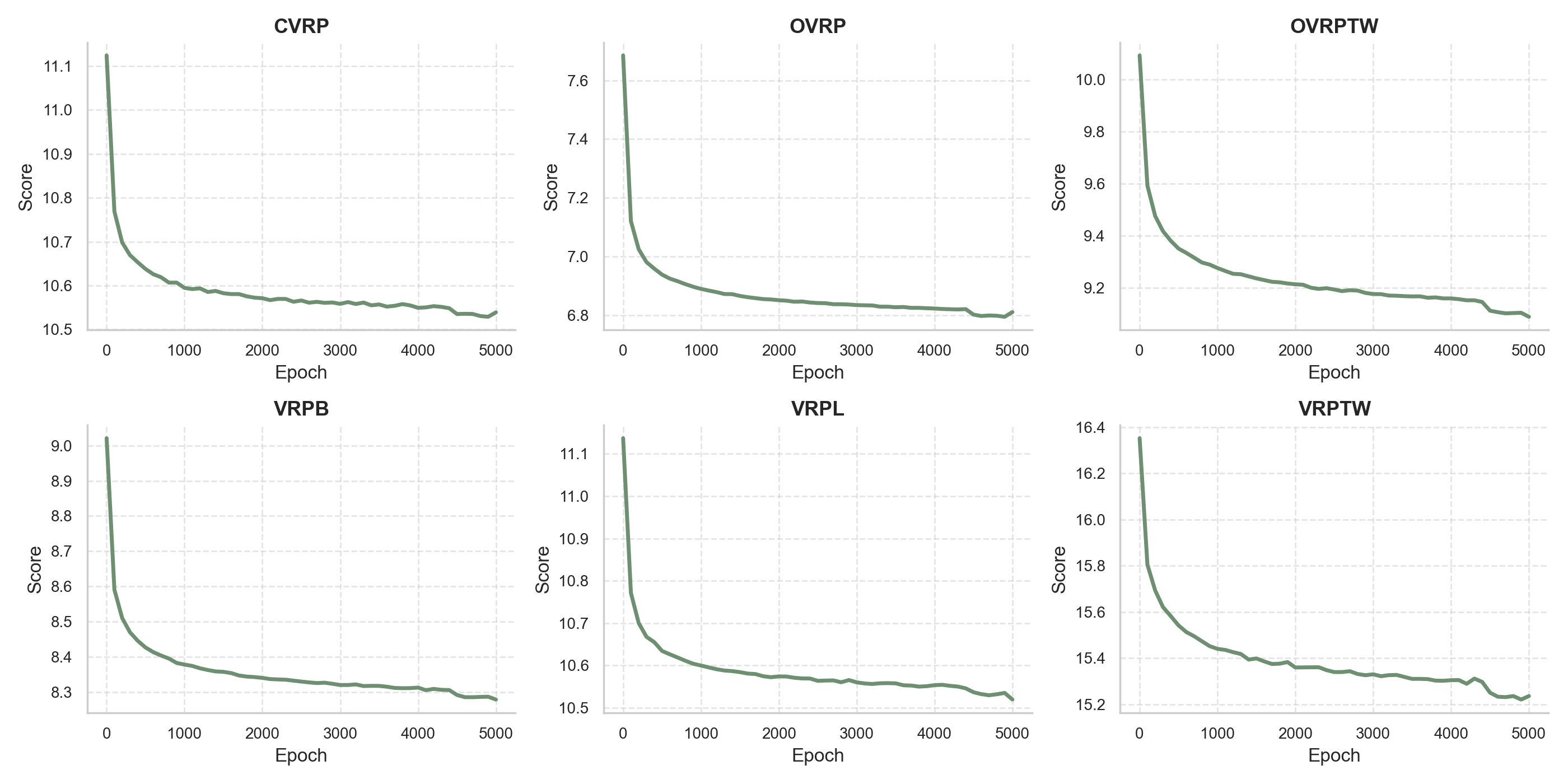}
    \caption{Training routing score over 5,000 epochs on the six seen VRP variants. Lower values are better. The learning rate is decayed during the final 10\% of training.}
    \label{fig:training_convergence}
\end{figure}

Figure~\ref{fig:training_convergence} reports the training routing score on the
six seen VRP variants. Across all variants, the score decreases rapidly during
the early epochs and then improves more gradually, remaining stable without
divergence. A further reduction is visible near the final 10\% of training,
coinciding with the scheduled learning-rate decay. Because the objective scales
differ across variants, the curves should be compared by their convergence
trends rather than their absolute values. These results support stable
optimization across heterogeneous constraint settings. They do not by
themselves establish improved generalization.

\subsection{Roles of the Number of Slots $K$ and Denoising Weight $\lambda$}
\label{sec:slot_denoising_sensitivity}
We study the sensitivity of SOLID to the number of slots $K$ and the weight
$\lambda$ assigned to the denoising objective. These two hyperparameters play
different roles. The ratio $K/N$ controls the capacity of the slot-based
structural representation: too few slots may force distinct routing structures
into the same representation, whereas a larger $K$ allows finer-grained
decomposition. The denoising weight controls the balance between the routing
objective and auxiliary representation learning through
\begin{equation}
\mathcal{L}=\mathcal{L}_{\mathrm{policy}}
+\lambda\mathcal{L}_{\mathrm{aux}}.
\end{equation}

\begin{figure}[htbp]
    \centering
    \includegraphics[width=\textwidth]{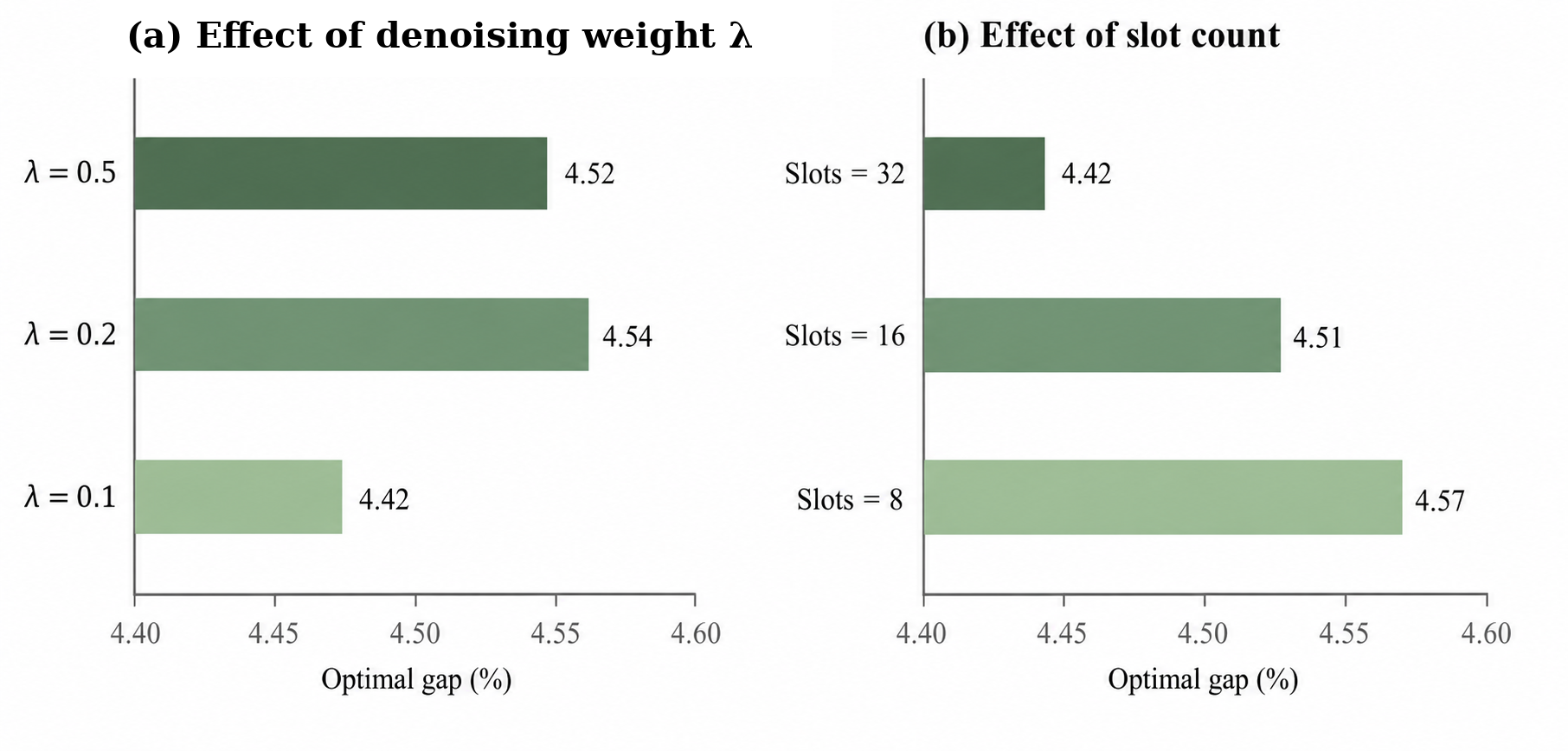}
    \caption{Sensitivity to the denoising weight $\lambda$ and number of slots $K$. Each ablation varies one hyperparameter while holding the remaining configuration fixed. Lower optimality gaps are better.}
    \label{fig:sensitivity}
\end{figure}

Figure~\ref{fig:sensitivity} reports the optimality gap obtained when varying
one hyperparameter while keeping the remaining configuration fixed. Lower
values are better. For the denoising weight, $\lambda=0.1$ achieves the lowest
gap of $4.42\%$, compared with $4.54\%$ for $\lambda=0.2$ and $4.52\%$ for
$\lambda=0.5$. The sensitivity is not strictly monotonic: $\lambda=0.5$
slightly improves upon $\lambda=0.2$, but both are worse than $\lambda=0.1$.
Thus, the experiment supports $\lambda=0.1$ as the preferred balance between
routing supervision and denoising regularization, rather than implying a
monotonic penalty as $\lambda$ increases. For the slot count, increasing $K$
from 8 to 16 and 32 reduces the gap from $4.57\%$ to $4.51\%$ and $4.42\%$,
respectively. The improvement suggests that eight slots are overly restrictive
in this setting, while 32 slots provide sufficient capacity to capture useful
routing structure. We therefore use $K=32$ and $\lambda=0.1$ in the main
experiments.

\subsection{Pathway and Auxiliary-Objective Controls}
\label{sec:pathway_controls}
Table~\ref{tab:pathway_controls} reports further controls on SOLID-POMO-MTL at
$n=50$. Removing the slot pointer ($\beta=0$) or the slot injection in the
encoder increases both gaps, and the slot pointer matters more. For the
auxiliary objective, noise itself is not essential: reconstructing $\mathbf{X}$
from the clean input and the slots performs almost as well as SOLID. This is
expected, because with
$\widetilde{\mathbf{X}}=\alpha\mathbf{X}+(1-\alpha)\boldsymbol{\epsilon}$
predicting the noise is a weighted reconstruction of the clean features,
$\lVert\boldsymbol{\epsilon}-\hat{\boldsymbol{\epsilon}}\rVert^2
=(\alpha/(1-\alpha))^2\lVert\mathbf{X}-\hat{\mathbf{X}}\rVert^2$, so
$\mathcal{L}_{\mathrm{aux}}$ acts as an auxiliary reconstruction regularizer.
The loss must however reach the slots of the same instance: giving the denoiser
the slots of another instance, or stopping the gradient to the slots, hurts
most on the unseen variants. Computing the auxiliary slots from the corrupted
input costs little, so the benefit does not come from a clean-feature shortcut.

\begin{table}[htbp]
\centering
\caption{Controls on SOLID-POMO-MTL at $n=50$: average optimality gap (\%) on
the seen and unseen variants.}
\label{tab:pathway_controls}
\begin{tabular}{llcc}
\toprule
Variant & Change & Seen & Unseen \\
\midrule
Slot pointer off & $\beta=0$ & 2.274 & 6.284 \\
Injection off & no slot cross-attention in the encoder & 2.158 & 6.023 \\
\midrule
Shuffled slots & denoiser receives the slots of another instance & 2.037 & 5.975 \\
Stop-gradient & no $\mathcal{L}_{\mathrm{aux}}$ gradient to the slots & 2.059 & 6.120 \\
Clean reconstruction & reconstruct $\mathbf{X}$ from clean $\mathbf{X}$ and $\mathbf{S}$ & 1.972 & 5.906 \\
Corrupted-input slots & auxiliary slots computed from $\widetilde{\mathbf{X}}$ & 1.992 & 5.924 \\
High noise only & $\alpha\sim\mathcal{U}(0,0.5)$ & 1.983 & 5.911 \\
Low noise only & $\alpha\sim\mathcal{U}(0.5,1)$ & 2.084 & 6.038 \\
\midrule
SOLID & & \textbf{1.970} & \textbf{5.891} \\
\bottomrule
\end{tabular}
\end{table}

\clearpage
\section{Slot Representation and Denoiser Analysis}
\label{sec:slot_representation_analysis}

\subsection{Qualitative Visualization of Latent Slot Abstractions}
\label{appendix:qualitative_analysis}

We visualize slot assignments across all 16 routing variants using shared
instances. For each problem scale ($N=50$ and $N=100$), the depot and customer
coordinates are fixed while variant-specific constraints, including time
windows, backhauls, and open routes, are changed. This controls for spatial
variation and makes differences in the assignments easier to interpret.

\begin{figure}[htbp]
    \centering
    \includegraphics[width=\textwidth]{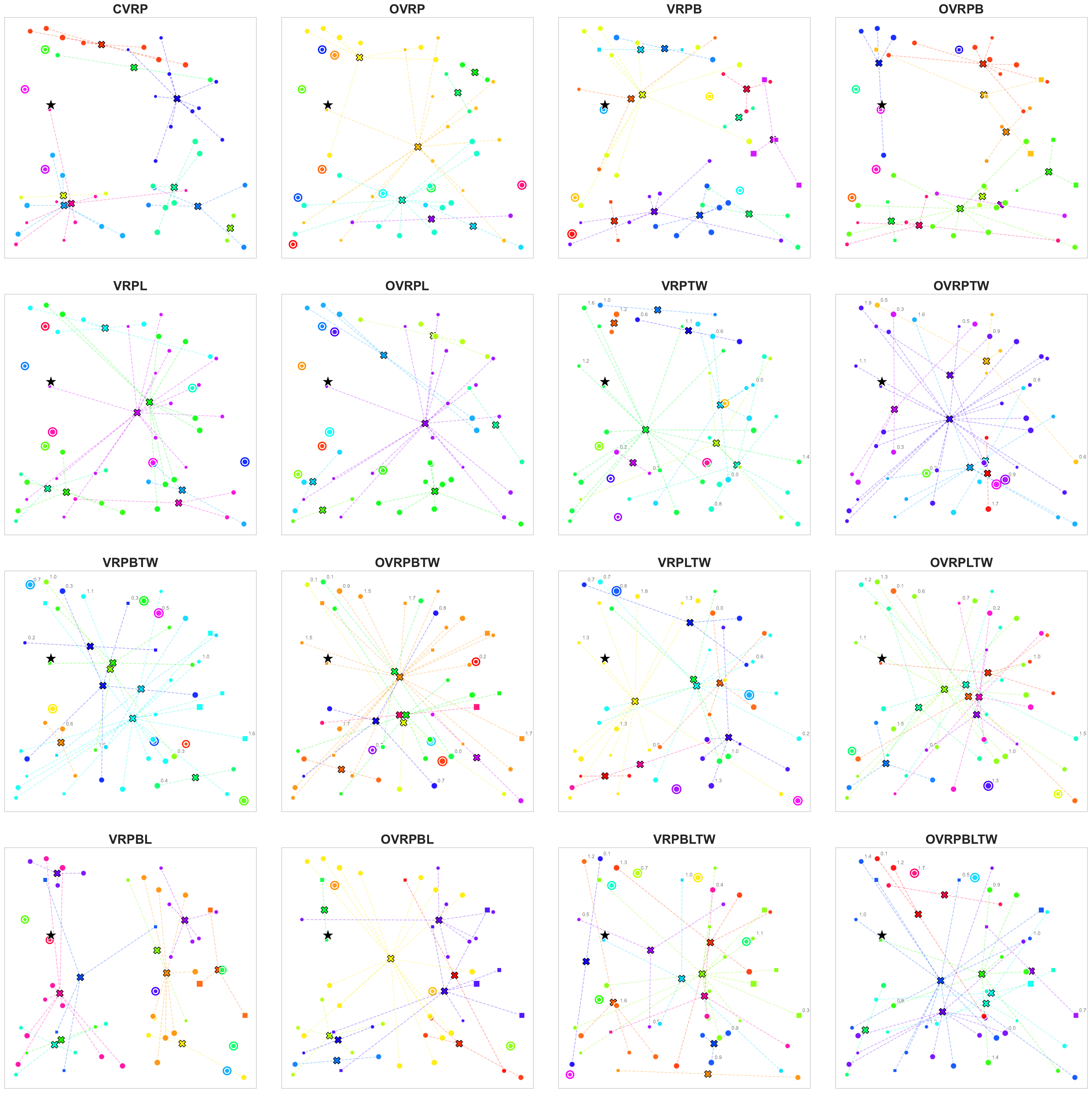}
    \caption{Visualization of Slot Attention across 16 routing variants on size 50 with a fixed geographic topology.}
    \label{fig:16_tasks_evolution_50}
\end{figure}

\begin{figure}[htbp]
    \centering
    \includegraphics[width=\textwidth]{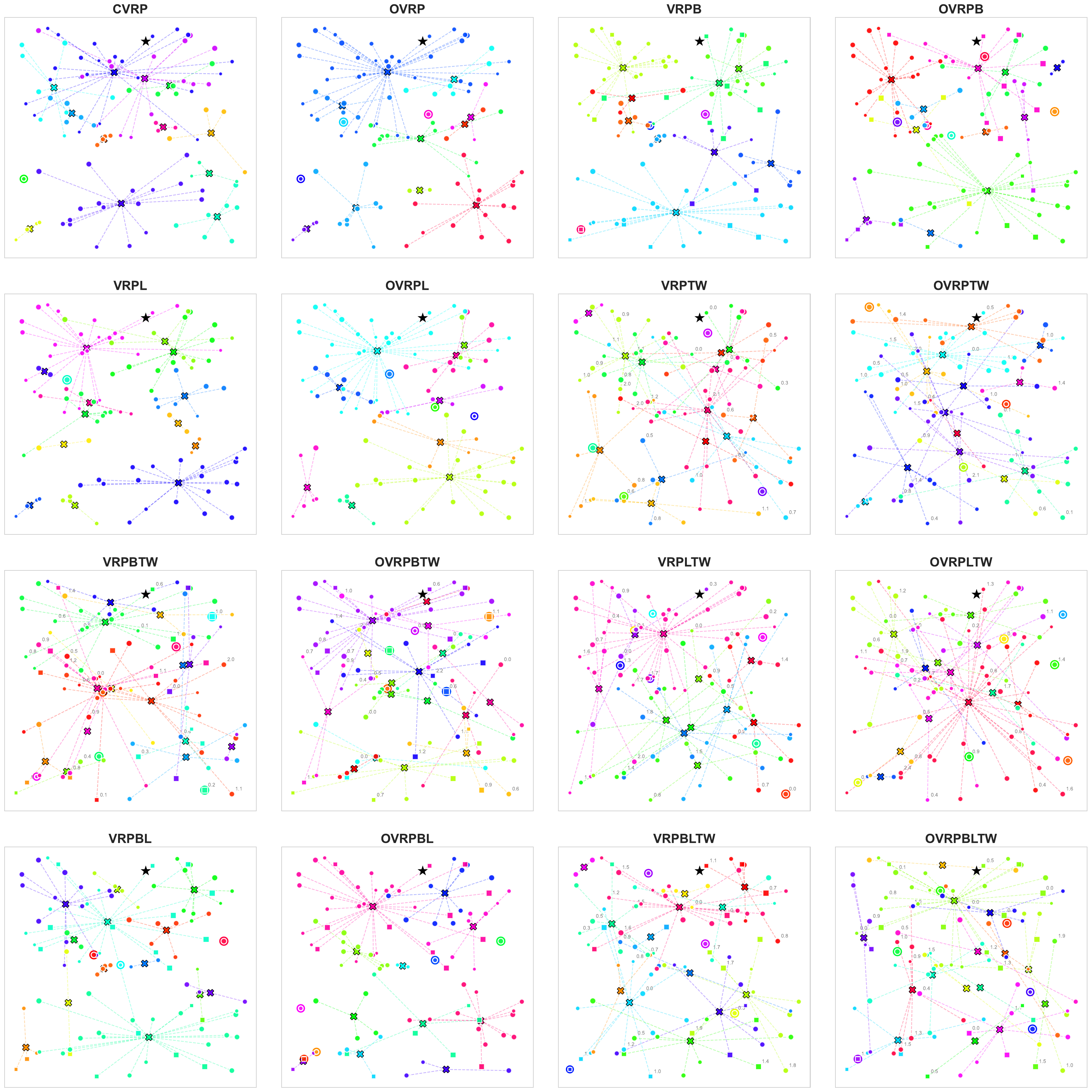}
    \caption{Visualization of Slot Attention across 16 routing variants on size 100 with a fixed geographic topology.}
    \label{fig:16_tasks_evolution_100}
\end{figure}

Figures~\ref{fig:16_tasks_evolution_50} and~\ref{fig:16_tasks_evolution_100}
show that the assignments vary with the active constraints even though the
coordinates are unchanged. Backhaul variants such as VRPB and OVRPBLTW, for
example, display visible changes in the grouping of linehaul and backhaul
customers. Similar regional patterns appear at both problem sizes. These
visualizations provide qualitative evidence that the slots respond to
constraint structure, but they do not by themselves establish generality or
scalability.

\subsection{Extended Cross-Problem Slot Consistency on Shared Instances}
\label{sec:appendix_consistency}

To isolate the effect of the denoising auxiliary objective on representation stability, we measure the consistency of slot assignments across different VRP variants evaluated on the \emph{same underlying instances}.
Specifically, we fix a set of customer locations and depot, and generate multiple problem variants by altering constraint configurations (e.g., capacity, open routes, backhauls).
This setup ensures that any difference in representations arises from task variation rather than instance variation.

\paragraph{Hard slot assignments.}
Let $\mathbf{A}^{(v)}\in\mathbb{R}^{N\times K}$ denote the final
node-to-slot membership scores for variant $v$, where $N$ is the number of
customers and $K$ is the number of slots. We convert the soft memberships to
a hard assignment
\begin{equation}
    a_i^{(v)}=\arg\max_{k\in\{1,\ldots,K\}} A_{ik}^{(v)}
    \qquad (i=1,\ldots,N).
    \label{eq:hard_slot_assignment}
\end{equation}
The depot is excluded because the metric is intended to compare customer
region assignments.

\paragraph{Permutation-invariant consistency.}
Slot indices have no intrinsic ordering, so assignments cannot be compared
using their raw labels. For variants $v$ and $w$, we first construct the
overlap matrix
\begin{equation}
    M_{k\ell}^{(v,w)}
    =\sum_{i=1}^{N}
    \mathbb{I}\!\left[a_i^{(v)}=k\ \land\ a_i^{(w)}=\ell\right].
\end{equation}
We then use the Hungarian algorithm to find the permutation
$\pi\in\mathfrak{S}_K$ that maximizes the matched overlap. The consistency
between the two assignments is
\begin{equation}
    \operatorname{Cons}(v,w)
    =\frac{100}{N}
    \max_{\pi\in\mathfrak{S}_K}
    \sum_{k=1}^{K}M_{k,\pi(k)}^{(v,w)}.
    \label{eq:slot_consistency}
\end{equation}
Thus, a customer contributes to the score when its assignments agree after
the best one-to-one relabeling of slots. The reported S$\leftrightarrow$S,
S$\leftrightarrow$U, and U$\leftrightarrow$U values average
Equation~\ref{eq:slot_consistency} over the corresponding variant pairs and
shared test instances.

\paragraph{Reference assignments.}
For the random baseline, every customer is assigned independently and
uniformly:
\begin{equation}
    a_i^{\mathrm{rand}}\sim
    \operatorname{Categorical}\!\left(\frac{1}{K},\ldots,\frac{1}{K}\right).
    \label{eq:random_slot_assignment}
\end{equation}
Independent draws are generated for the two variants before applying
Equation~\ref{eq:slot_consistency}. Because the slot labels are optimally
matched, the finite-sample random score can exceed the unaligned expectation
$100/K$.

The geometric baseline ignores all demands and active constraints and
partitions only the customer coordinates
$\mathbf{x}_i\in[0,1]^2$. Its assignments and centroids solve
\begin{equation}
    \left(\mathbf{a}^{\mathrm{geo}},
    \{\boldsymbol{\mu}_k\}_{k=1}^{K}\right)
    =
    \arg\min_{\mathbf{a},\,\{\boldsymbol{\mu}_k\}}
    \sum_{i=1}^{N}
    \left\lVert
    \mathbf{x}_i-\boldsymbol{\mu}_{a_i}
    \right\rVert_2^2.
    \label{eq:geometric_slot_assignment}
\end{equation}
We run $k$-means independently for each task evaluation and align the
resulting cluster labels using Equation~\ref{eq:slot_consistency}. Therefore,
this baseline is constraint-agnostic by construction. Any disagreement
between two runs arises from the non-convex clustering solution and its
initialization rather than from the active VRP constraints.

\begin{figure}[t]
    \centering
    \includegraphics[width=0.7\textwidth]{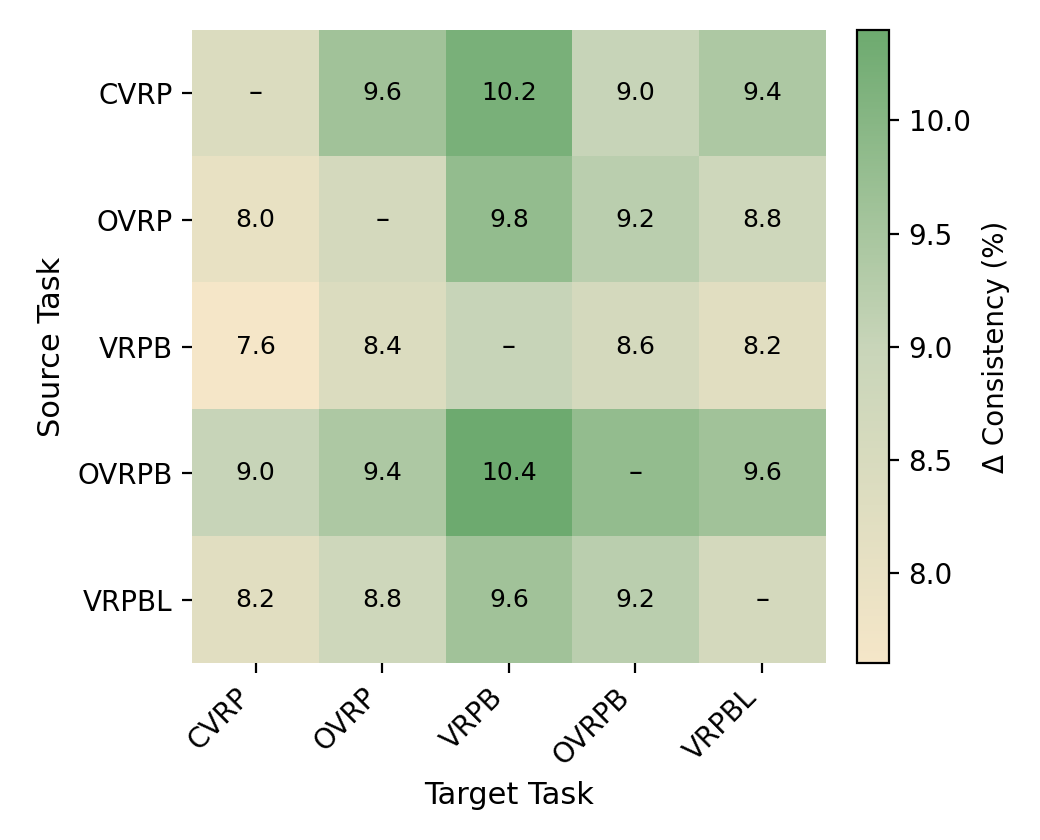}
    \caption{
    Cross-problem consistency gains from the denoising auxiliary objective.
    Each cell reports the improvement in slot consistency (\%) when training with the denoising objective compared with removing it, evaluated on identical underlying instances across different VRP variants.
    Rows denote the source task and columns denote the target task.
    Higher values indicate that denoising supervision encourages more stable and transferable structural representations across problem settings.
    }
    \label{fig:consistency_matrix}
\end{figure}

Figure~\ref{fig:consistency_matrix} reports the improvement in slot consistency
obtained with the denoising objective. Each cell measures the percentage-point
increase for a source--target task pair evaluated on shared instances. Gains
range from 7.6 to 10.4 percentage points and are generally larger between
structurally different variants, such as CVRP and VRPB. This pattern is
consistent with denoising acting as a representation regularizer, although
consistency alone does not establish that the assignments improve routing
decisions.

The aggregate results are reported in the two slot-analysis tables of the main
paper rather than duplicated here. The consistency table places the learned
assignments between two references: random assignment measures chance-level
agreement, whereas geometric $k$-means measures
consistency obtainable from coordinates alone. The downstream table tests
whether each assignment scheme is useful to the routing policy when the
decoder and training protocol are held fixed.

The geometric baseline is comparatively stable because it does not use the
active constraints, but its downstream gap is worse than that of the learned
slots. Stability alone is therefore insufficient. The assignments must also
encode structure relevant to routing decisions.

\subsection{Denoiser-Depth Sensitivity}
\label{sec:denoiser_depth_sensitivity}
The denoiser-depth ablation varies only the number of transformer layers in
the auxiliary branch. Because this branch is removed at inference, the
ablation isolates the amount of training-time denoising capacity rather
than changing the deployed routing~model.

\begin{table*}[t]
\centering
\caption{Ablation on denoiser depth for SOLID-POMO-MTL across the 16 VRP variants ($n=50$ and $n=100$). The two-layer configuration is the default used in the main experiments and reproduces the SOLID-POMO results of the primary benchmark figure in the main paper.}
\label{tab:denoiser_depth_final}

\footnotesize
\setlength{\tabcolsep}{2.5pt}

\begin{tabular}{llcc @{\hspace{1.5em}} llcc}
\toprule
 & & \textbf{n=50} & \textbf{n=100} & & & \textbf{n=50} & \textbf{n=100} \\
\textbf{Task} & \textbf{Model} & \textbf{Gap} & \textbf{Gap} & \textbf{Task} & \textbf{Model} & \textbf{Gap} & \textbf{Gap} \\
\midrule
\multirow{4}{*}{CVRP} & SOLID-POMO-MTL 1 layer & 0.961\% & 1.778\% & \multirow{4}{*}{VRPBL} & SOLID-POMO-MTL 1 layer & \textbf{1.853\%} & 1.596\% \\
 & SOLID-POMO-MTL 2 layers & \textbf{0.958\%} & \textbf{1.726\%} &  & SOLID-POMO-MTL 2 layers & 1.904\% & \textbf{1.591\%} \\
 & SOLID-POMO-MTL 3 layers & 0.997\% & 1.752\% &  & SOLID-POMO-MTL 3 layers & 1.908\% & 1.625\% \\
 & SOLID-POMO-MTL 4 layers & 0.981\% & 1.785\% &  & SOLID-POMO-MTL 4 layers & 1.939\% & 1.652\% \\
\midrule
\multirow{4}{*}{OVRP} & SOLID-POMO-MTL 1 layer & 2.509\% & 3.363\% & \multirow{4}{*}{VRPBTW} & SOLID-POMO-MTL 1 layer & 8.890\% & 7.358\% \\
 & SOLID-POMO-MTL 2 layers & 2.495\% & \textbf{3.220\%} &  & SOLID-POMO-MTL 2 layers & \textbf{8.703\%} & \textbf{7.265\%} \\
 & SOLID-POMO-MTL 3 layers & 2.491\% & 3.287\% &  & SOLID-POMO-MTL 3 layers & 8.957\% & 7.336\% \\
 & SOLID-POMO-MTL 4 layers & \textbf{2.450\%} & 3.428\% &  & SOLID-POMO-MTL 4 layers & 8.813\% & 7.356\% \\
\midrule
\multirow{4}{*}{VRPB} & SOLID-POMO-MTL 1 layer & 1.628\% & 1.497\% & \multirow{4}{*}{VRPLTW} & SOLID-POMO-MTL 1 layer & 2.564\% & \textbf{1.704\%} \\
 & SOLID-POMO-MTL 2 layers & \textbf{1.567\%} & \textbf{1.452\%} &  & SOLID-POMO-MTL 2 layers & \textbf{2.512\%} & 1.723\% \\
 & SOLID-POMO-MTL 3 layers & 1.681\% & 1.495\% &  & SOLID-POMO-MTL 3 layers & 2.528\% & 1.730\% \\
 & SOLID-POMO-MTL 4 layers & 1.619\% & 1.579\% &  & SOLID-POMO-MTL 4 layers & 2.633\% & 1.810\% \\
\midrule
\multirow{4}{*}{VRPL} & SOLID-POMO-MTL 1 layer & 0.143\% & 0.397\% & \multirow{4}{*}{OVRPBL} & SOLID-POMO-MTL 1 layer & 6.104\% & 7.204\% \\
 & SOLID-POMO-MTL 2 layers & \textbf{0.135\%} & 0.369\% &  & SOLID-POMO-MTL 2 layers & \textbf{5.997\%} & 7.328\% \\
 & SOLID-POMO-MTL 3 layers & 0.179\% & \textbf{0.366\%} &  & SOLID-POMO-MTL 3 layers & 6.485\% & \textbf{6.941\%} \\
 & SOLID-POMO-MTL 4 layers & 0.148\% & 0.425\% &  & SOLID-POMO-MTL 4 layers & 6.258\% & 7.249\% \\
\midrule
\multirow{4}{*}{VRPTW} & SOLID-POMO-MTL 1 layer & 3.541\% & 5.101\% & \multirow{4}{*}{OVRPBTW} & SOLID-POMO-MTL 1 layer & 9.624\% & 10.144\% \\
 & SOLID-POMO-MTL 2 layers & \textbf{3.472\%} & \textbf{5.014\%} &  & SOLID-POMO-MTL 2 layers & \textbf{9.339\%} & \textbf{10.030\%} \\
 & SOLID-POMO-MTL 3 layers & 3.599\% & 5.110\% &  & SOLID-POMO-MTL 3 layers & 9.570\% & 10.142\% \\
 & SOLID-POMO-MTL 4 layers & 3.623\% & 5.168\% &  & SOLID-POMO-MTL 4 layers & \textbf{9.563\%} & 10.205\% \\
\midrule
\multirow{4}{*}{OVRPTW} & SOLID-POMO-MTL 1 layer & 3.326\% & 4.069\% & \multirow{4}{*}{OVRPLTW} & SOLID-POMO-MTL 1 layer & 3.487\% & 4.132\% \\
 & SOLID-POMO-MTL 2 layers & \textbf{3.194\%} & 4.023\% &  & SOLID-POMO-MTL 2 layers & \textbf{3.401\%} & \textbf{4.017\%} \\
 & SOLID-POMO-MTL 3 layers & 3.283\% & \textbf{3.992\%} &  & SOLID-POMO-MTL 3 layers & 3.515\% & 4.024\% \\
 & SOLID-POMO-MTL 4 layers & 3.354\% & 4.180\% &  & SOLID-POMO-MTL 4 layers & 3.521\% & 4.244\% \\
\midrule
\multirow{4}{*}{OVRPB} & SOLID-POMO-MTL 1 layer & 6.150\% & 7.168\% & \multirow{4}{*}{VRPBLTW} & SOLID-POMO-MTL 1 layer & 9.016\% & 7.635\% \\
 & SOLID-POMO-MTL 2 layers & \textbf{5.989\%} & 7.261\% &  & SOLID-POMO-MTL 2 layers & \textbf{8.986\%} & 7.597\% \\
 & SOLID-POMO-MTL 3 layers & 6.564\% & \textbf{6.944\%} &  & SOLID-POMO-MTL 3 layers & 9.052\% & 7.645\% \\
 & SOLID-POMO-MTL 4 layers & 6.368\% & 7.226\% &  & SOLID-POMO-MTL 4 layers & 9.050\% & \textbf{7.591\%} \\
\midrule
\multirow{4}{*}{OVRPL} & SOLID-POMO-MTL 1 layer & 2.562\% & 3.406\% & \multirow{4}{*}{OVRPBLTW} & SOLID-POMO-MTL 1 layer & 9.859\% & 10.186\% \\
 & SOLID-POMO-MTL 2 layers & 2.543\% & \textbf{3.268\%} &  & SOLID-POMO-MTL 2 layers & \textbf{9.534\%} & \textbf{10.104\%} \\
 & SOLID-POMO-MTL 3 layers & 2.584\% & 3.282\% &  & SOLID-POMO-MTL 3 layers & 9.720\% & 10.229\% \\
 & SOLID-POMO-MTL 4 layers & \textbf{2.537\%} & 3.386\% &  & SOLID-POMO-MTL 4 layers & 9.809\% & 10.308\% \\
\midrule
\bottomrule
\end{tabular}
\end{table*}

\subsection{Fine-Tuning Curves on Representative Unseen Variants}
\label{sec:full_finetuning_curves}
\begin{figure}[htbp]
    \centering
    \begin{subfigure}[t]{0.48\textwidth}
        \centering
        \includegraphics[width=\linewidth]{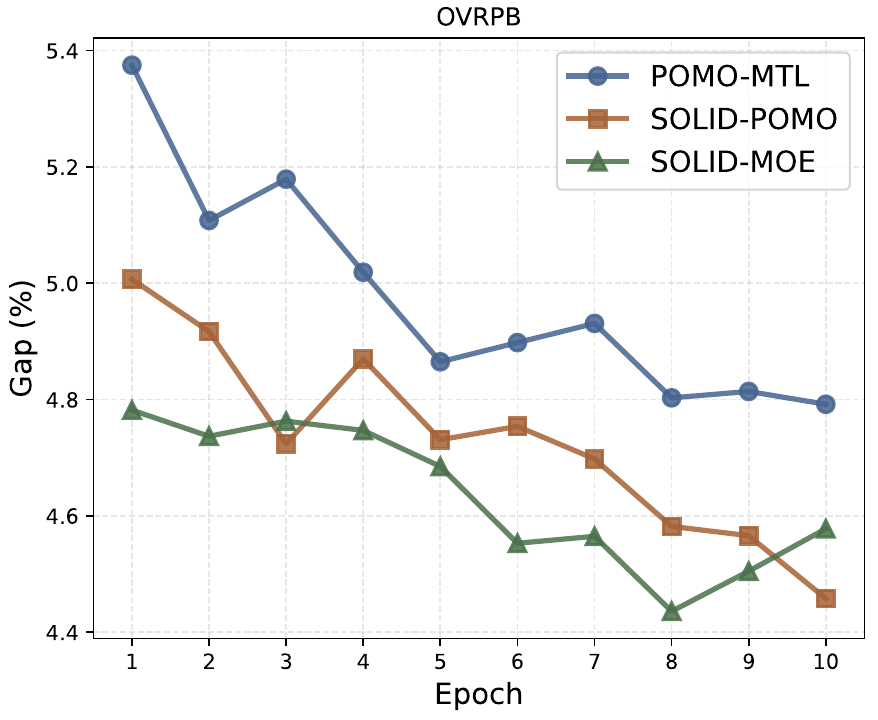}
        \caption{OVRPB}
    \end{subfigure}
    \hfill
    \begin{subfigure}[t]{0.48\textwidth}
        \centering
        \includegraphics[width=\linewidth]{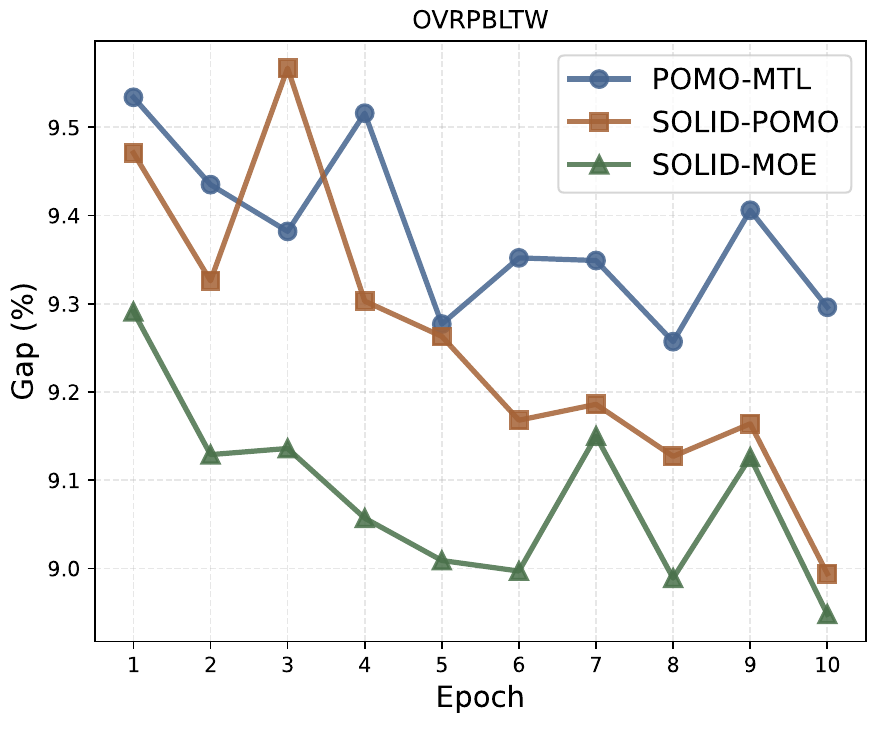}
        \caption{OVRPBLTW}
    \end{subfigure}
    \caption{Fine-tuning performance on representative unseen VRP variants.
    Plot labels SOLID-POMO and SOLID-MOE denote SOLID-POMO-MTL and
    SOLID-MVMoE, respectively.}
    \label{fig:appendix_finetuning}
\end{figure}

Figure~\ref{fig:appendix_finetuning} expands the fine-tuning comparison for
OVRPB and OVRPBLTW at $n=50$. These variants combine constraints that are not
observed jointly during training and therefore test adaptation under limited
target data. The curves are reported as representative examples rather than a
complete per-variant fine-tuning benchmark.

\clearpage
\section{Limitations}
\label{sec:limitations}

\subsection{Runtime and Training-Cost Overhead of the Denoising Module}
\label{sec:denoising_runtime_overhead}
The denoiser adds parameters and computation only during training. It is
removed at inference, so deployment uses the slot-conditioned encoder and
dual-pointer decoder alone. We do not report a controlled GPU-hour ablation
that isolates the denoiser's training overhead. Consequently, claims of
efficiency are restricted to inference-time overhead rather than total
training cost.

\subsection{Scalability Caveats Beyond Tested Instance Sizes}
\label{sec:scalability_caveats}
The controlled experiments cover $n\in\{50,100\}$. CVRPLIB provides evidence
of transfer to moderately larger instances, but these results do not establish
asymptotic scalability. Slot Attention still requires node--slot interactions
of order $\mathcal{O}(NK)$, while the dense backbone retains its original
attention complexity. Performance and memory use for substantially larger
instances therefore remain open questions.

\subsection{Seed Variability of the Primary Training Protocol}
\label{sec:seed_variability_limit}
The primary results in the benchmark figure of the main paper use the full
5,000-epoch, 100-million-instance training protocol described in
Appendix~\ref{sec:single_seed_protocol}. Each method is trained once under this
protocol because every run requires substantial H100 compute, and a complete
multi-seed rerun of all six compute-matched methods across the two backbone
families is beyond the current compute budget. Consequently, the seen-variant
improvements in panel~(a) of that figure, several of which are below 0.1
percentage points, should be interpreted cautiously because we cannot rule out
that they fall within run-to-run variation.

The three-seed study in Appendix~\ref{sec:three_seed}
(Table~\ref{tab:three_seed}) uses the less expensive CaDA-style protocol as a
partial proxy for training variability. Its standard deviations range from
approximately 0.04 to 0.11 percentage points, comparable to some of the smaller
improvements under the primary protocol. The zero-shot gains on unseen variants
in panel~(b) are typically larger and are therefore less sensitive to this
concern, although they remain single-seed results.

\subsection{Limited Scope of the Hyperparameter Sensitivity Analysis}
\label{sec:sensitivity_scope_limit}
The sensitivity analysis for the number of slots $K$ and denoising weight
$\lambda$ in Appendix~\ref{sec:slot_denoising_sensitivity}
(Figure~\ref{fig:sensitivity}) uses one backbone (SOLID-POMO-MTL), one problem
scale, and the aggregate average over all 16 variants rather than per-variant
results. The selected values, $K=32$ and $\lambda=0.1$, are then used unchanged
for both the POMO-MTL and MVMoE backbones and for $n\in\{50,100\}$.

We have not established that these settings are optimal, or near-optimal, for
SOLID-MVMoE, for $n=100$, or for individual variants with substantially
different constraint structures. Per-backbone, per-scale, or per-variant tuning
could select different values of $K$ and $\lambda$. In particular, some
SOLID-MVMoE results may reflect hyperparameters selected using a different
backbone rather than settings optimized specifically for MVMoE.

\subsection{Scope of the Conceptual Interpretation}
\label{sec:theoretical_claim_scope}
Appendix~\ref{sec:theoretical_insights} presents the information-bottleneck
view only as a conceptual interpretation. Dimensional compression through
slots does not by itself imply reduced mutual information, invariance, or a
generalization guarantee. The empirical results, rather than this
interpretation, are the basis of the paper's performance claims.

\clearpage
\section{Conceptual Information-Bottleneck Interpretation}
\label{sec:theoretical_insights}

The information-bottleneck principle~\citep{tishby2000information} motivates
representations that retain task-relevant information while discarding
irrelevant variation. SOLID has a related architectural intuition: Slot
Attention maps $N$ node embeddings to $K$ slot vectors, with $K\ll N$, so the
global branch must summarize the instance through a lower-dimensional set of
representations. This dimensional bottleneck encourages compression, but it
does not by itself establish a reduction in mutual information or guarantee
better generalization.

The auxiliary denoising loss supplies dense supervision to this compressed
branch. Predicting the Gaussian component from mixture-corrupted node features while
conditioning on the slots encourages the slots to preserve information useful
across corruption levels. This mechanism can be interpreted as a
representation regularizer, but the loss is not a variational estimator of
mutual information and is not optimized as an information-bottleneck
objective.

Finally, the decoder combines node- and slot-level score tensors using the
query-dependent gate $\beta(\mathbf{q}_t)$. This operation mixes two
decision signals of equal node-wise dimensionality. It is distinct from the
corruption coefficient $\alpha$ used by the denoiser. We therefore make no
formal information-theoretic claim about the gate, the number of slots, or
the resulting generalization error. The slot-consistency, downstream
assignment, and routing results provide the empirical evidence for the
proposed design.

\end{document}